\PassOptionsToPackage{table,dvipsnames}{xcolor}
\documentclass{adobe_research}
\usepackage[T1]{fontenc}
\usepackage{lmodern}
\usepackage{multirow}
\usepackage{soul}
\usepackage{pifont}
\usepackage[T1]{fontenc}
\usepackage[table]{xcolor}
\usepackage{graphicx}
\usepackage{amsmath,amssymb}
\usepackage{bbm}
\usepackage{makecell}
\usepackage[dvipsnames]{xcolor}
\usepackage{color, colortbl}
\usepackage{caption}
\usepackage{algorithm}
\usepackage{algpseudocode}
\usepackage{booktabs}
\usepackage{tabularx}
\usepackage{array}
\usepackage{ragged2e} 

\usepackage{xspace}
\usepackage{booktabs}
\usepackage{colortbl}

\usepackage{tikz}
\usetikzlibrary{arrows.meta,positioning,calc,fit,backgrounds}
\makeatletter
\DeclareRobustCommand\onedot{\futurelet\@let@token\@onedot}
\def\@onedot{\ifx\@let@token.\else.\null\fi\xspace}

\makeatother

\usepackage{amsthm}
\newcommand{\sg}{\operatorname{sg}}

\newcommand{\Normal}{\mathcal{N}}

\usepackage{float}
\usepackage[export]{adjustbox}

\usepackage{flafter}

\usepackage{etoolbox}
\makeatletter
\patchcmd{\mymaketitle}{%
  \vskip 0.45cm
}{%
  \vskip 0.05cm
\ifdefined\teasercapbox\else\newsavebox\teasercapbox\fi
\sbox\teasercapbox{\parbox{\textwidth}{%
  \captionof{figure}{\textbf{Plan2Stream generates continuous streams across eight tasks.} The second and bottom rows show hour-long T2AV and TA2AV outputs. Other clips span 5--60\,s. Waveforms show generated or input audio. All outputs are $960\times544$ at 24\,fps.}%
  \label{fig:teaser}}}
\noindent\makebox[\textwidth][c]{%
  \ifdim\pagegoal=\maxdimen
    \includegraphics[width=\dimexpr\paperwidth-1.2cm\relax,height=\textheight,keepaspectratio]{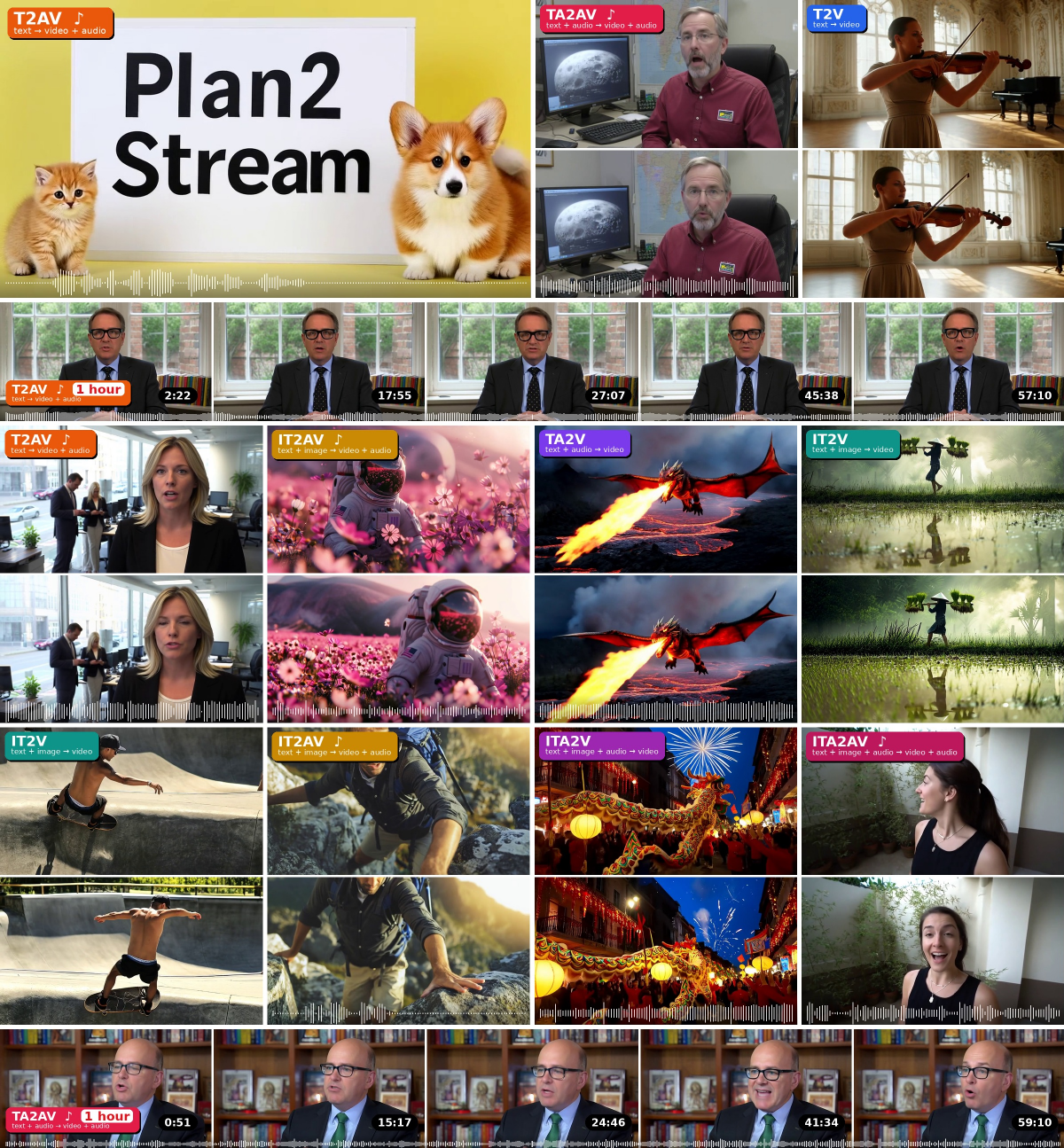}%
  \else
    \includegraphics[width=\dimexpr\paperwidth-1.2cm\relax,height=\dimexpr\pagegoal-\pagetotal-\ht\teasercapbox-\dp\teasercapbox-0.4cm\relax,keepaspectratio]{figures/teaser.pdf}%
  \fi}
\par\vskip 1pt
\noindent\usebox\teasercapbox

  \vskip 0.03cm
}{}{}

\patchcmd{\mymaketitle}{\tcbset{top=0.5cm}}{\tcbset{top=0.22cm}}{}{}
\patchcmd{\mymaketitle}{\tcbset{bottom=0.5cm}}{\tcbset{bottom=0.22cm}}{}{}
\patchcmd{\mymaketitle}{\vskip 0.5cm}{\vskip 0.12cm}{}{}
\makeatother

\usepackage{newtxtext}

\newcommand{\E}{\mathbb{E}}

\usepackage{algpseudocode}
\definecolor{catgray}{gray}{0.92}

\usepackage[dvipsnames]{xcolor} 
\definecolor{FutureOrange}{HTML}{EC866D}

\DeclareRobustCommand{\PlanTwoStreamTitle}{%
  \mbox{%
    \raisebox{-.12em}[0pt][0pt]{%
      \includegraphics[height=1.05em,trim=70bp 300bp 13bp 246bp,clip]{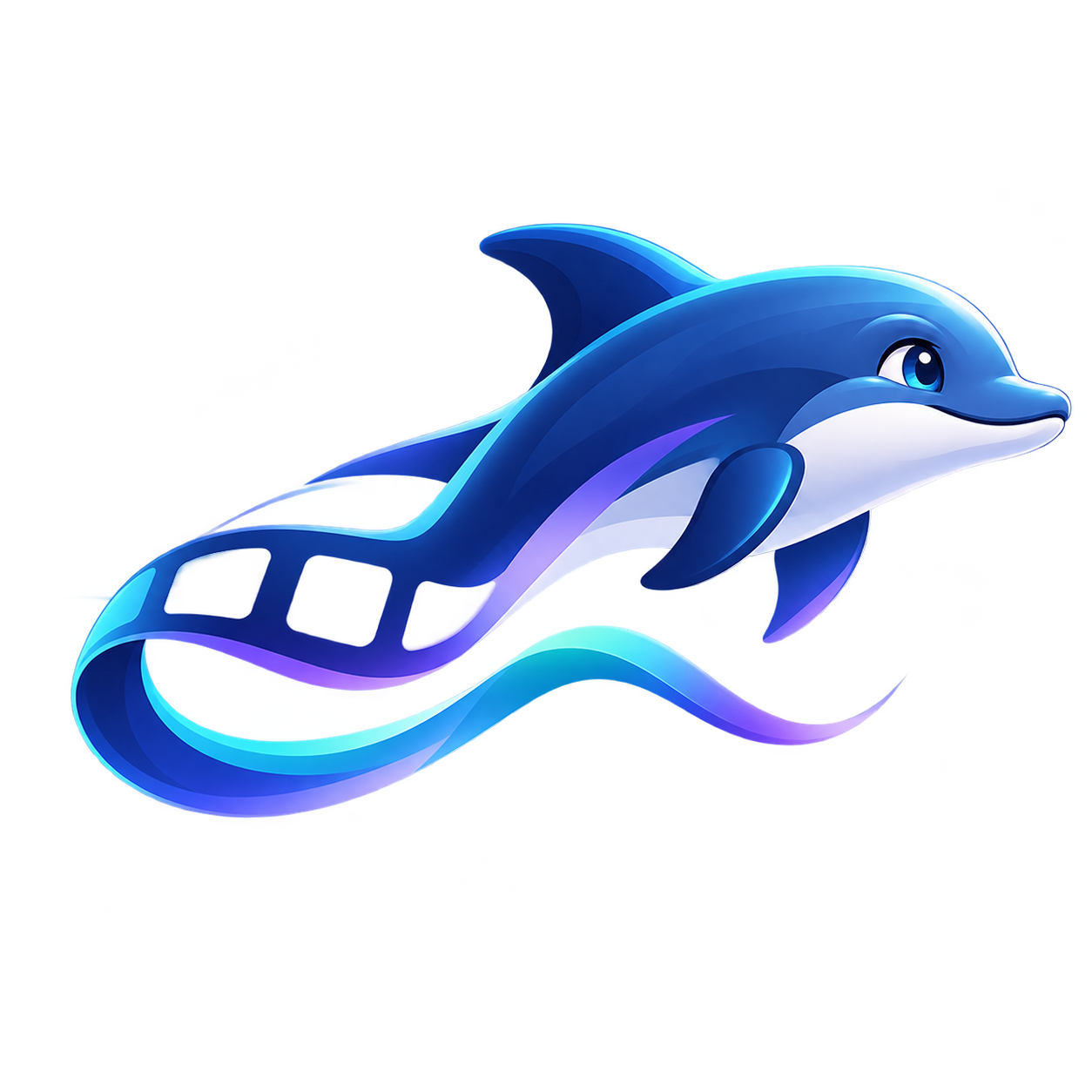}}%
    \kern.16em%
    \textcolor[HTML]{2864D7}{P}%
    \textcolor[HTML]{2378DE}{l}%
    \textcolor[HTML]{208CE0}{a}%
    \textcolor[HTML]{20A3D7}{n}%
    \textcolor[HTML]{25B8CF}{2}%
    \textcolor[HTML]{378EDB}{S}%
    \textcolor[HTML]{5279DD}{t}%
    \textcolor[HTML]{696AD9}{r}%
    \textcolor[HTML]{805DD1}{e}%
    \textcolor[HTML]{9654C5}{a}%
    \textcolor[HTML]{AB4CB8}{m}}%
}
\title{\texorpdfstring{\PlanTwoStreamTitle}{Plan2Stream}: Real-Time Long Audio-Video Generation with Continuous Planning}

\author[1,2]{Lin Zhao}
\author[2]{Xinru Jiang}
\author[1]{Zhengang Li}
\author[1]{Hyeonho Jeong}
\author[1]{Hongwu Peng}
\author[1]{Haoran You}
\author[1]{Ohiremen Dibua}
\author[1]{Yan Kang}
\author[2]{Xue Lin}
\author[1]{Yifan Gong}

\affiliation[1]{Adobe Research}
\affiliation[2]{Northeastern University}

\abstract{
\begin{center}
{\Large\sffamily\bfseries Abstract}
\end{center}
\vspace{0.5\baselineskip}

\begingroup
\justifying
Streaming generation faces a trade-off: larger temporal chunks can improve temporal coherence, while smaller chunks reduce output latency.
Plan-then-synthesis designs offer a way to ease this tension by using compact long-range plans to guide synthesis in shorter chunks.
However, real-time long streaming poses two challenges:
waiting for the full plan delays output, while using all
accumulated plans increases cost and extends the plan
context beyond the lengths seen during training.
To address these challenges, we present \textbf{Plan2Stream}, a two-stage system that continuously plans ahead of synthesis, so synthesis begins once the first plan chunk is ready and each short synthesis chunk receives future guidance throughout denoising.
Our \textit{Training-Aligned Rolling Guidance} and
\textit{Plan-Aligned RoPE} keep the plan context bounded
and temporally aligned with synthesis while preserving
the short-clip training layout.
To enable high-quality output in real time, we jointly distill both stages for four-step generation using an on-policy hybrid formulation that unifies distinct audio and video objectives through their respective conditional moments.
We extend training to long self-generated rollouts and use a distributed runtime to overlap planning, synthesis, and decoding for continuous output.
Plan2Stream supports \textbf{eight} text-, image-, and audio-conditioned tasks with a single model, and generates \textbf{hour-scale} streams with an end-to-end throughput of \textbf{58 FPS at $640 \times 352$ and 24 FPS at $960 \times 544$}.
\par

\vspace{0.5\baselineskip}
{\small\raggedright
\textbf{Project page:} \href{https://lin-zhao-resolve.github.io/Plan2Stream/}{\texttt{https://lin-zhao-resolve.github.io/Plan2Stream/}}\par
\textbf{Correspondence:} Lin Zhao at \href{mailto:zhao.lin1@northeastern.edu}{zhao.lin1@northeastern.edu}\par}

\endgroup

}

\begin{document}

\maketitle

\section{Introduction}
\label{sec:introduction}


Recent advances in generative modeling have enabled video and joint audio--video generation from inputs such as text and images.
To support continuous output over long sequences, streaming models generate and deliver content chunk by chunk~\cite{huang2025selfforcing,yang2025longlive}.
The chunk size determines how much content is modeled bidirectionally at once.
Larger temporal chunks can improve generation quality by jointly modeling content over a longer interval, while smaller chunks can reduce output latency by requiring fewer tokens to be processed per chunk~\cite{ma2026flexforcing,huang2026speculative}.

\begin{figure*}[t]
  \centering
  \includegraphics[width=1.0\linewidth]{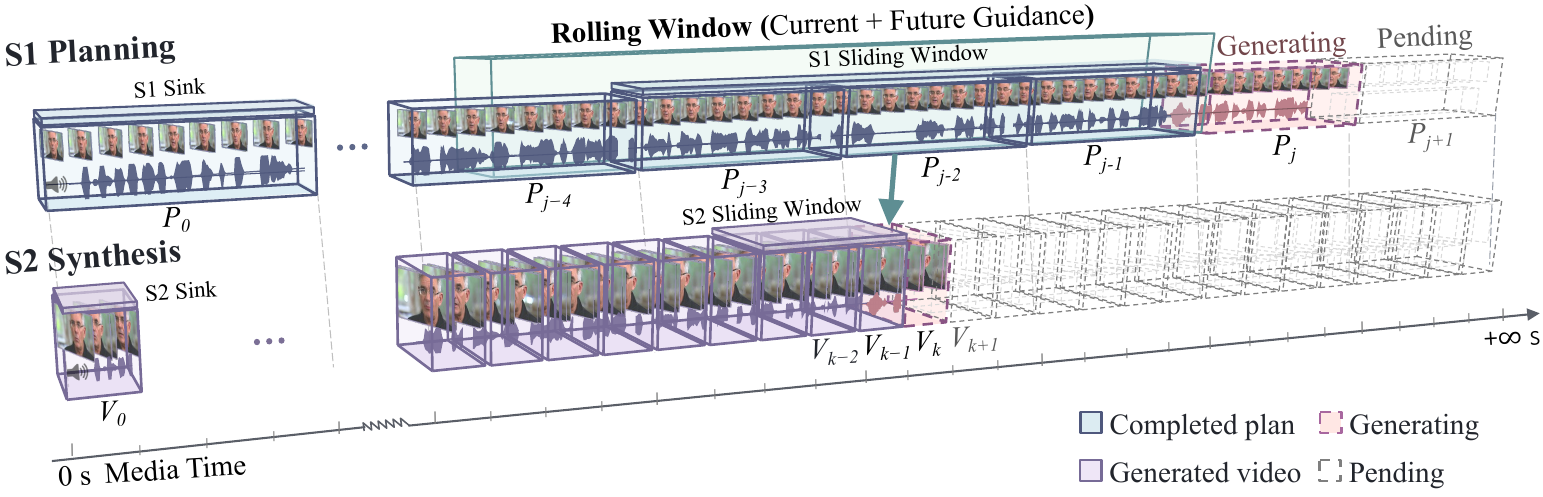}
 \caption{\textbf{Concurrent planning and synthesis in Plan2Stream.} The two stages share model parameters and retain separate sink tokens and recent histories. Each plan chunk covers a longer interval of media time than a synthesis chunk. A rolling window of completed plans covers the current video
chunk and extends beyond it to provide future guidance.}
    \label{fig:streaming-system}
\end{figure*}

A plan-then-synthesis design separates compact planning from detailed synthesis~\cite{hacohen2026ltx2,chandratreya2026millivid}.
We build on this separation to combine the temporal modeling benefits of larger chunks with the low output latency of smaller chunks in streaming generation.
At a lower spatial resolution and frame rate, planning can jointly model content over longer intervals with fewer tokens.
Guided by the plans, synthesis generates shorter video chunks with lower latency, using future context throughout denoising to help maintain coherence across chunks.
However, the separation alone does not ensure continuous,
real-time generation over long sequences.
Generating the full plan before starting synthesis delays
the first video chunk, increasing startup latency for
longer sequences.
Starting synthesis before the full plan is complete allows
earlier output, but conditioning on all accumulated plans
makes the context and computational cost grow with sequence
length.
\emph{How can the system be trained and coordinated to generate coherent long audio--video streams in real time?}


We present \textbf{Plan2Stream}, a unified system for real-time generation of long video and audio--video streams.
The system supports \textbf{eight} generation tasks with
different combinations of text, image, and audio inputs
\textbf{using a single set of model weights}.
As shown in \cref{fig:streaming-system}, our pipeline runs \textbf{planning and synthesis concurrently}: synthesis begins once the first plan chunk is ready and incorporates newly completed plans as generation proceeds.
%
%
To sustain future guidance over long streams, our
\textit{Training-Aligned Rolling Guidance} bounds the plan
context while preserving the local conditioning layout learned
from short clips.
As the windows advance, \textit{Plan-Aligned RoPE} maintains
temporal alignment among plans, current video, and cached
history in bounded coordinates.

To enable real-time inference throughout the pipeline, we
jointly distill planning and synthesis for four-step generation.
For our multimodal backbone, we find that applying distribution matching (DMD)~\cite{yin2024dmd} to both modalities compromises audio quality, while applying moment matching (MMD)~\cite{salimans2024mmd} to both limits visual fidelity.
We therefore develop an \textbf{on-policy hybrid distillation
framework} that unifies distinct audio and video objectives
through their respective conditional moment matching.
%

We extend on-policy training to \textbf{long rollouts} to learn
from generated histories as plan windows advance, using the
same plan-window updates and history caching as streaming inference.
%
%
Our \textbf{distributed streaming runtime} allocates resources according to the different computational demands of planning and synthesis and overlaps generation with decoding to maintain real-time output.

Plan2Stream achieves an end-to-end throughput of 58~FPS at
$640 \times 352$ and 24 FPS at $960 \times 544$ and supports
continuous generation of \textbf{hour-scale} audio--video streams.
Experiments show strong generation quality across tasks
for both short clips and long streams.

\section{Related Work}
\label{sec:related-work}

\noindent \textbf{Streaming video and audio--video generation.}
Autoregressive diffusion enables streaming generation from previously generated content~\cite{chen2024diffusionforcing,yin2025causvid,huang2025selfforcing}.
Recent methods improve long video generation by limiting
the history retained across chunks, reducing error accumulation,
and accelerating inference~\cite{yang2025longlive,liu2025rolling,yuan2026helios,chen2026longlive2,zhao2026omnimem}.
Flex-Forcing~\cite{ma2026flexforcing} uses larger temporal
chunks early in denoising and smaller chunks in later steps,
combining broader temporal modeling with earlier output.
Joint audio--video models generate video and audio
together~\cite{low2025ovi,wang2025universe1,hacohen2026ltx2}.
For streaming output, OmniForcing~\cite{su2026omniforcing}
and Hallo-Live~\cite{li2026hallolive} distill these models
for causal, few-step generation.
TaoMate~\cite{gan2026taomate}, Encore~\cite{pan2026encore}
and LiveAvatar~\cite{huang2026liveavatar} further study how to maintain visual and audio continuity
across successive chunks during long generation.
Vidu S2-Avatar~\cite{zhang2026vidus2} combines causal audio--video generation with a spatial refiner for real-time character streaming.
Concurrent TaoMate-HD~\cite{gan2026taomatehd} accelerates
streaming audio--video generation through progressive
denoising at two spatial resolutions within each chunk.
Plan2Stream runs planning and synthesis concurrently at
different temporal scales, providing future plan guidance
throughout the denoising of each short synthesis chunk.

\medskip
\noindent \textbf{Hierarchical planning and synthesis.}
Coarse representations can establish temporal structure before detailed generation.
NUWA-XL~\cite{yin2023nuwaxl} first generates global keyframes
and then recursively fills the gaps between them.
MMPL~\cite{xiang2025mmpl} and MilliVid~\cite{chandratreya2026millivid} overlap autoregressive keyframe planning with parallel video synthesis.
These visual planning methods do not demonstrate sustained
real-time audio--video streaming.
For joint audio--video generation,
Baton~\cite{tu2026baton} uses semantic plans to guide synthesis
and aligns them with diffusion latents through Relative
Semantic RoPE.
Plan2Stream develops this planning principle into a unified
system for continuous real-time video and audio--video streaming
through the joint design of its architecture, training,
and distributed execution.

\begin{figure*}[t]
  \centering
  \includegraphics[width=0.9\linewidth]{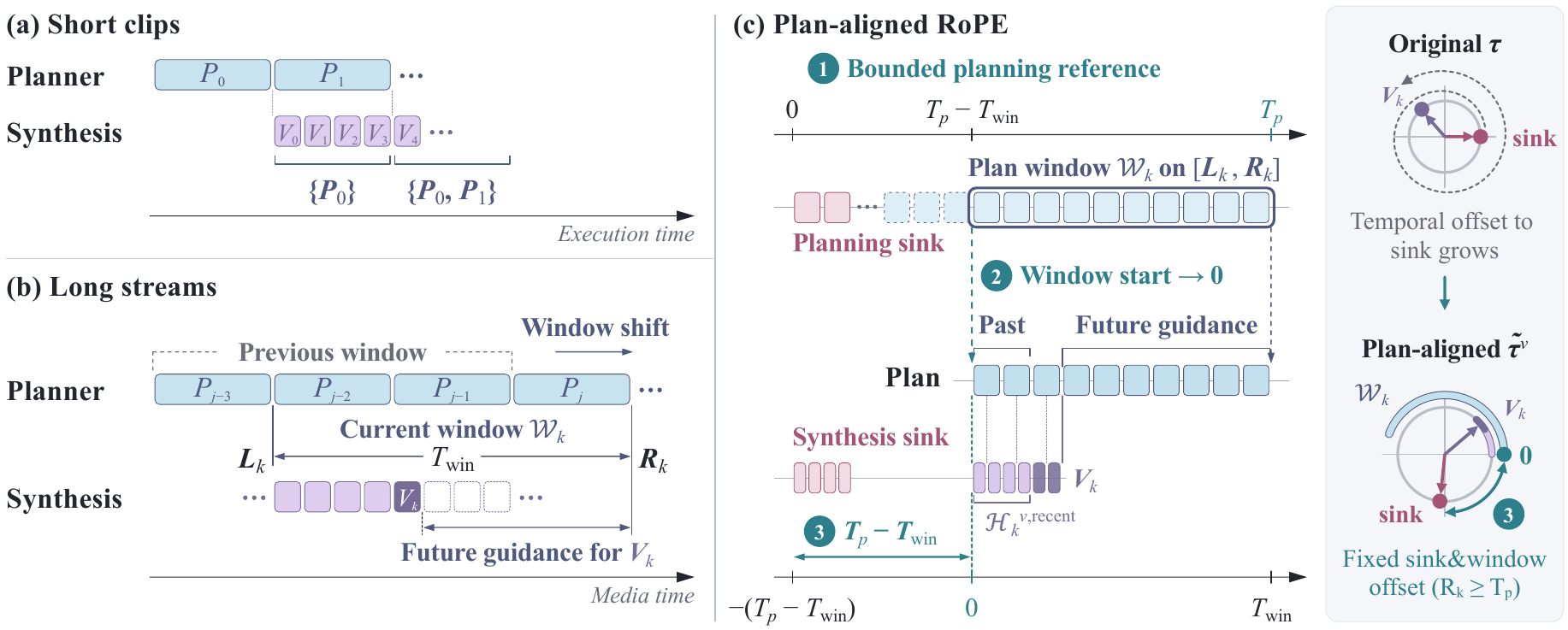}
  \caption{\textbf{{Streaming plan guidance and temporal alignment.}}
  (a) For short clips, each synthesis chunk uses the plan chunks
completed before its generation begins.
(b) For long streams, the window advances with $R_k$ aligned
to the end of a completed plan chunk, retaining future
guidance for $V_k$.
(c) Plan-Aligned RoPE bounds planning coordinates by $T_p$
and uses $L_k$ as the synthesis origin.
For fixed-duration windows, the synthesis sink offset
remains constant when $R_k\geq T_p$.}
  \label{fig:rolling-guidance-rope}
\end{figure*}

\medskip
\noindent \textbf{Distillation for autoregressive generation.}
Distribution matching~\cite{yin2024dmd} and moment
matching~\cite{salimans2024mmd} enable few-step diffusion sampling.
CausVid~\cite{yin2025causvid} extends DMD to distill a
bidirectional video teacher into a few-step causal student.
Based on this, Self Forcing~\cite{huang2025selfforcing} trains video diffusion models using self-generated histories.
Causal Forcing~\cite{zhu2026causal} uses a causal model for
ODE initialization, and CMD~\cite{bandyopadhyay2026context}
conditions teacher supervision on the history and conditions
available to the student.
RAVEN~\cite{lu2026raven} and Self Gradient
Forcing~\cite{zhuang2026selfgradientforcing} propagate
later chunk losses through history encoding without
backpropagating through the full sampling trajectory.

\section{Plan2Stream: Real-Time Planning and Synthesis}
\label{sec:system-design}
\label{sec:method}

\subsection{Task Formulation and System Overview}
\label{sec:system-overview}

We consider real-time, continuous generation of unbounded long video and audio--video streams. Every task takes a text prompt (T) that can change over time, optionally with a reference image (I) and/or input audio (A), which form the task conditions $\mathcal{C}$, and outputs video (V) or audio--video (AV), giving eight tasks: T2V, IT2V, TA2V, ITA2V, T2AV, IT2AV, TA2AV, and ITA2AV. Content is indexed by its media time $\tau$, the timestamp within the stream, and each chunk is conditioned on the prompt segment covering its interval.
Real-time generation over long streams requires throughput that matches or exceeds the output frame rate, low first-output latency, and bounded per-chunk computation.
We start from a bidirectional multimodal model pretrained on
short clips and adapt it for causal streaming generation of
long sequences.
Plan2Stream runs this model as a two-stage system that continuously plans ahead of synthesis as in Figure~\ref{fig:streaming-system}, with \textbf{parameters $\theta$ shared across stages and tasks}. Planning generates compact visual or joint audio--visual plans, at half the output width, height, and frame rate, in chunks spanning several synthesis chunks.
Synthesis generates short chunks at full resolution and frame rate, guided by completed plans.

\subsection{Streaming Planning and Synthesis}
\label{sec:streaming-planning-synthesis}
\label{sec:rolling-planning}

\noindent \textbf{Streaming Planning.}
Let $P_j$ denote the $j$-th plan chunk and $\mathcal{H}^{p}_j$ its retained history, consisting of persistent sink tokens and recent plan tokens under sliding window attention (SWA)~\cite{xiao2024streamingllm}.
Given task conditions $\mathcal{C}$ and the text prompt $u^p_j$ for the current chunk, the planner samples:
\begin{equation}
    P_j \sim p_{\theta}
    \bigl(\,\cdot\mid\mathcal{H}^{p}_j,\mathcal{C},u^p_j\bigr),
    \label{eq:streaming-plan}
\end{equation}
where $p_\theta$ denotes the shared conditional generation distribution.
\noindent \textbf{Streaming Synthesis.} Let $V_k$ denote the $k$-th synthesis chunk, containing video and, when the task generates audio, the accompanying audio, and let $\mathcal{H}^v_k$ denote its retained history of sink and recent synthesis tokens.
Its plan context $\mathcal{W}_k$ is the completed plan content available when generation of $V_k$ begins.
Given $\mathcal{C}$ and the prompt segment $u^v_k$, synthesis samples
\begin{equation}
V_k \sim p_\theta\big(\cdot \mid \mathcal{H}^v_k, \mathcal{W}_k, \mathcal{C}, u^v_k\big).
\end{equation}
Synthesis queries attend to cached keys and values of the plan context, whereas plan tokens never attend to synthesis tokens, so planning proceeds independently and plan features are reused across synthesis chunks.
Within the duration of short clips, $\mathcal{W}_k$ contains all plan chunks completed before $V_k$ begins as in Figure~\ref{fig:rolling-guidance-rope}(a): synthesis starts from $P_0$ while the planner generates $P_1$, and later chunks use both once $P_1$ is complete.
Because each plan chunk spans several synthesis chunks, $\mathcal{W}_k$ extends beyond $V_k$ on the media timeline and provides future guidance throughout denoising, even though the two stages run concurrently.

\noindent \textbf{Training-Aligned Rolling Guidance.}
\label{sec:streaming-synthesis}
For long streams, using all completed plan chunks as $\mathcal{W}_k$ would make per-chunk cost grow with stream length and extend the plan context beyond the lengths seen in short-clip training.
We therefore construct a rolling plan window that keeps the plan context bounded and preserves the local conditioning layout as generation continues (Figure~\ref{fig:rolling-guidance-rope}(b)).
For each synthesis chunk $V_k$, $\mathcal{W}_k$ contains completed plan content within the time interval $[L_k,R_k]$.
Let $j_k$ index the last completed plan chunk available when
generation of $V_k$ begins. We write:
\begin{equation}
    \mathcal{W}_k
    =
    \operatorname{Crop}_{[L_k,R_k]}
    \bigl(P_0,\ldots,P_{j_k}\bigr),
    \label{eq:rolling-plan-window}
\end{equation}
where $\operatorname{Crop}$ denotes cropping on the media timeline.
We construct and update $\mathcal{W}_k$ according to three rules:
(1) \textit{Fixed duration.}
Once sufficient plan content is available, we maintain a fixed
window duration $T_{\mathrm{win}}$, matching the temporal span
of the short-clip training context.
(2) \textit{Matched coverage.}
We choose how far the plan window extends before the start
and after the end of $V_k$ on the media timeline.
These past and future durations match the plan coverage
used for video chunks during short-clip training.
(3) \textit{Align updates.}
We set $R_k$ to the timestamp of the last latent in a
completed planner chunk, matching the plan-prefix
boundaries used during training.
Several consecutive synthesis chunks use the same plan window.
When the window advances, $R_k$ moves to the end of the next
completed planner chunk, while $L_k$ shifts forward by the
same amount to keep the window duration fixed:
\begin{equation}
    L_k = R_k - T_{\mathrm{win}}.
    \label{eq:rolling-plan-boundaries}
\end{equation}

\subsection{Plan-Aligned RoPE}
\label{sec:plan-aligned-rope}

Rolling guidance bounds the plan context, but using global timestamps for RoPE~\cite{su2024roformer} would still make positional offsets between current content and persistent sinks grow with stream length.
As shown in Figure~\ref{fig:rolling-guidance-rope}(c), we use bounded local temporal coordinates to align plan conditions, current video tokens, and cached history.
%
%

\noindent \textbf{Bounded planning coordinates.}
To keep the temporal distance between the planning sink and
current content bounded, we set a fixed coordinate limit $T_p$.
We choose this limit to accommodate the sink, recent history,
and current chunk.
For each plan chunk $P_j$, we shift the current chunk and its
recent history by the same amount:
\begin{equation}
    d_j=\max\{0,e_j-T_p\},
    \qquad
    \widetilde{\tau}^{p}=\tau-d_j,
    \label{eq:bounded-plan-rope}
\end{equation}
where $e_j$ is the timestamp of the last latent in $P_j$,
$d_j$ is the temporal shift, $\tau$ is a token's timestamp
on the common media timeline, and $\widetilde{\tau}^{p}$
is its shifted coordinate.
The coordinates remain unchanged when $e_j\le T_p$.
Otherwise, the shift places the last latent at $T_p$
while preserving the temporal offsets between the current
chunk and its recent history.
The planning sink retains its original coordinates.

\noindent \textbf{Plan-aligned synthesis coordinates.}
For $V_k$, we use the plan window's left boundary $L_k$
as the temporal origin:
\begin{equation}
    \widetilde{\tau}^{v}(x)=\tau(x)-L_k,
    \quad
    x\in\mathcal{W}_k\cup V_k\cup
    \mathcal{H}^{v,\mathrm{recent}}_k,
    \label{eq:aligned-synthesis-rope}
\end{equation}
where $\tau(x)$ and $\widetilde{\tau}^{v}(x)$ are the original and shifted temporal coordinates of token $x$, respectively, and $\mathcal{H}^{v,\mathrm{recent}}_k$ contains the recent tokens in $\mathcal{H}^{v}_k$, excluding the persistent sink.
This mapping places the plan window's left boundary at zero
while preserving the temporal offsets among the plan conditions,
current video chunk, and recent history.

\noindent \textbf{Synthesis sink placement.}
The synthesis sink retains content from the stream's beginning,
so subtracting $L_k$ would move it progressively farther
from the plan window.
We instead place it relative to the window using the bounded
planning reference:
\begin{equation}
    \begin{aligned}
        d_k^{\mathrm{vis}} &= \max\{0,R_k-T_p\},\\
        \widetilde{\tau}^{v}(x)
        &= \tau(x)+d_k^{\mathrm{vis}}-L_k,
    \end{aligned}
    \label{eq:aligned-sink-rope}
\end{equation}
where $d_k^{\mathrm{vis}}$ is the planning shift evaluated
at $R_k$.
Once $R_k-L_k=T_{\mathrm{win}}$ and $R_k\ge T_p$,
the sink coordinate becomes
$\tau(x)-(T_p-T_{\mathrm{win}})$,
giving each sink token a fixed offset from the window's origin.

\section{Hybrid Distillation for Few-Step Generation}
\label{sec:training}
\label{sec:objective}

\definecolor{dmdred}{HTML}{D62728}
\definecolor{mmdblue}{HTML}{1F77B4}
\begin{figure*}[!t]
  \centering
  \resizebox{0.9\textwidth}{!}{%
  \begin{minipage}{\textwidth}
  \scriptsize
  \setlength{\tabcolsep}{0pt}
  \newcommand{\failimg}[1]{\raisebox{-0.5\height}{\includegraphics[width=0.94\linewidth]{figures/#1}}}
  \newcommand{\failspec}[1]{\raisebox{-0.5\height}{\includegraphics[width=0.94\linewidth,height=0.1275\linewidth]{figures/#1}}}
  \newcommand{\faillabel}[1]{\raisebox{-0.5\height}{\rotatebox{90}{\textbf{#1}}}}
  \newcommand{\failtitle}[1]{{\rmfamily\bfseries\fontsize{10}{12}\selectfont #1}}
  \newcommand{\faillegend}[1]{{\rmfamily\fontsize{8.5}{10}\selectfont #1}}
  \newcommand{\failtime}[1]{\makebox[0.235\linewidth]{#1}}
  \newcommand{\failkey}[1]{\textcolor{#1}{\rule[0.5ex]{10pt}{1.2pt}}}
  \begin{minipage}[t]{0.488\textwidth}
    \centering
    \begin{tabular}{@{}c@{\hspace{3pt}}c@{}}
      & \failtitle{(a) Video: uniform MMD flickers} \\[1pt]
      & \makebox[0.94\linewidth]{\failtime{0.2\,s}\hfill\failtime{0.5\,s}\hfill\failtime{2.5\,s}\hfill\failtime{4.0\,s}} \\
      \faillabel{DMD} & \failimg{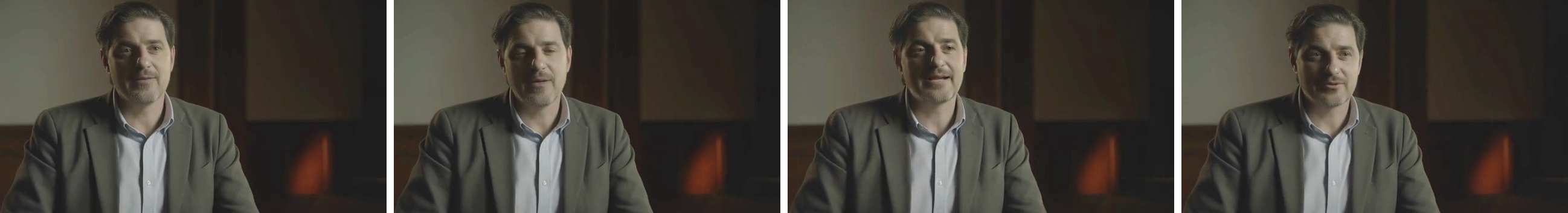} \\[1.5pt]
      \faillabel{MMD} & \failimg{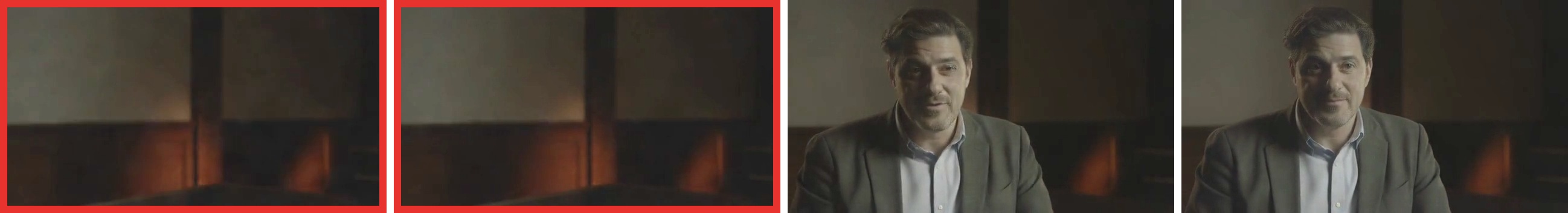} \\[1.5pt]
      \faillabel{Flicker} & \failimg{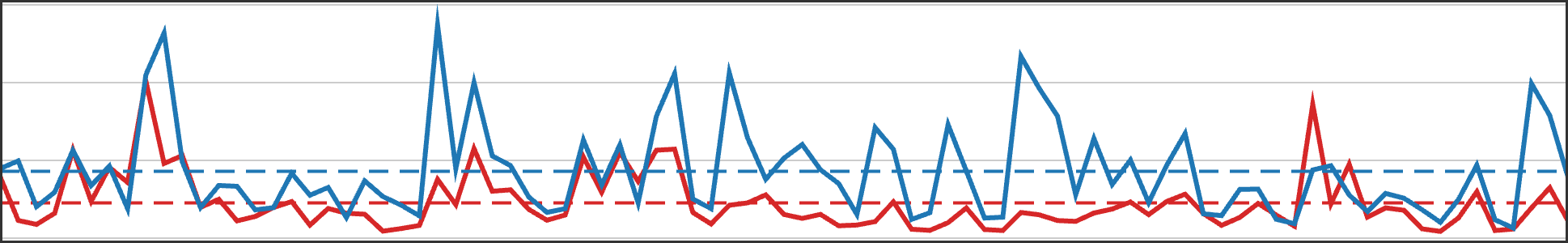} \\
      \noalign{\vskip 4pt}
      & \faillegend{\failkey{dmdred}~DMD (mean 0.18)\hspace{3pt}\failkey{mmdblue}~MMD (mean 0.34)\hspace{3pt}dashed: mean} \\
    \end{tabular}
  \end{minipage}\hfill
  \begin{minipage}[t]{0.488\textwidth}
    \centering
    \begin{tabular}{@{}c@{\hspace{3pt}}c@{}}
      & \failtitle{(b) Audio: uniform DMD makes audio noisy} \\[1pt]
      & \makebox[0.94\linewidth]{0\,s\hfill 4.7\,s} \\
      \faillabel{DMD} & \failspec{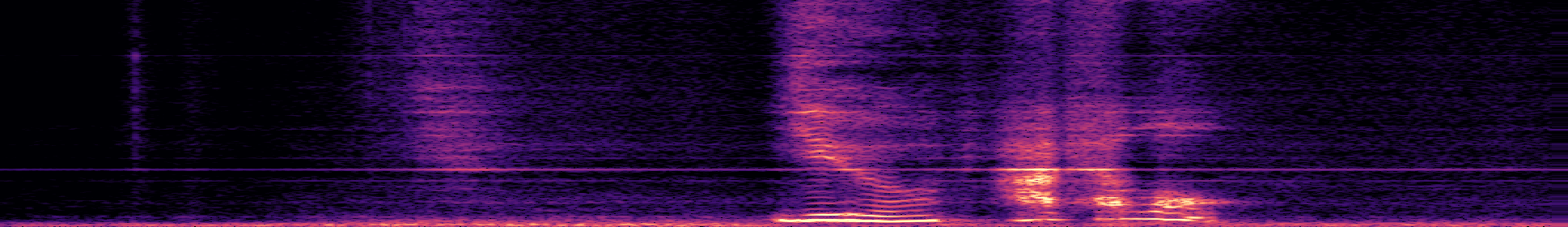} \\[1.5pt]
      \faillabel{MMD} & \begin{tikzpicture}[baseline=(im.center)]
        \node[inner sep=0,anchor=south west] (im) at (0,0) {\includegraphics[width=0.94\linewidth,height=0.1275\linewidth]{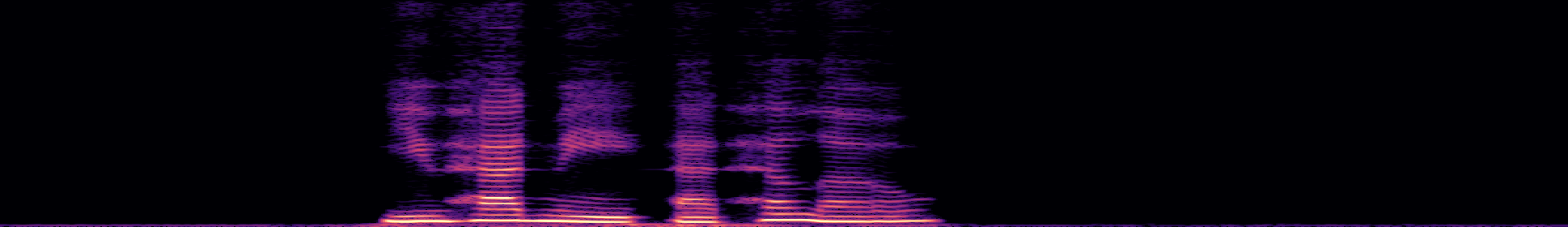}};
        \begin{scope}[x={(im.south east)},y={(im.north west)}]
          \draw[red,line width=1pt] (0.243,0.03) rectangle (0.598,0.97);
        \end{scope}
      \end{tikzpicture} \\[1.5pt]
      \faillabel{Energy} & \begin{tikzpicture}[baseline=(im.center)]
        \node[inner sep=0,anchor=south west] (im) at (0,0) {\includegraphics[width=0.94\linewidth,height=0.121\linewidth]{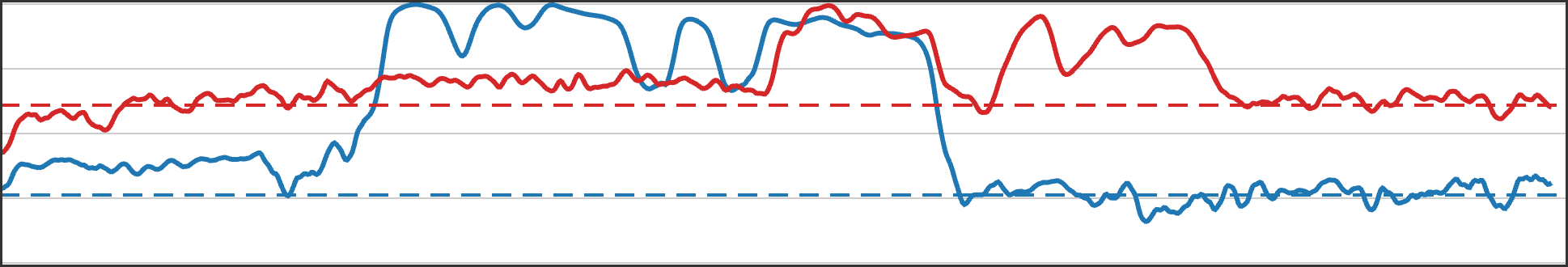}};
        \begin{scope}[x={(im.south east)},y={(im.north west)}]
          \draw[mmdblue,line width=0.6pt,|-|] (0.243,1.04) -- node[above=-1.5pt,font=\tiny\bfseries,inner sep=1pt] {MMD: speech only} (0.598,1.04);
          \node[anchor=north east,font=\tiny\bfseries,text=dmdred,inner sep=1pt] at (0.995,0.97) {DMD: noisy};
          \node[anchor=south east,font=\tiny\bfseries,text=mmdblue,inner sep=1pt] at (0.995,0.30) {MMD: silent in pauses};
        \end{scope}
      \end{tikzpicture} \\
      \noalign{\vskip 4pt}
      & \faillegend{\failkey{dmdred}~DMD\hspace{3pt}\failkey{mmdblue}~MMD\hspace{3pt}dashed: background level (\textminus31 vs.\ \textminus59\,dB)} \\
    \end{tabular}
  \end{minipage}
  \end{minipage}%
  }\par
  \caption{\textbf{Limitations of uniform distillation for audio and video.} (a) Uniform MMD shows missing content and stronger flicker than DMD. (b) Uniform DMD introduces background noise during speech pauses, while uniform MMD remains quieter.}
  \label{fig:dmd-mmd-failure}
\end{figure*}

To enable real-time streaming, we train the shared multimodal
backbone for causal, few-step generation in both planning
and synthesis.
Following causal adaptation, we apply our hybrid distillation
objective using ground-truth histories for initialization
and generated rollouts for on-policy refinement.

\subsection{Causal Adaptation}
\label{sec:causal-adaptation}
\label{app:causal-adaptation-details}
We adapt the bidirectional backbone for autoregressive
planning and synthesis, following the stage-specific chunk
boundaries in Section~\ref{sec:streaming-planning-synthesis}.
We jointly denoise each chunk, allowing its tokens to attend
to one another, retained history, and task conditions,
but not to future output chunks.

Adaptation combines diffusion forcing~\cite{chen2024diffusionforcing}
with clean-history teacher forcing~\cite{zhu2026causal}.
We use noisy ground-truth histories to improve robustness to
imperfect context and clean histories to learn coherent
continuations from real data.
The adapted model serves as a multi-step causal teacher and
initializes the student for few-step distillation in both
stages~\cite{bandyopadhyay2026context}.

\subsection{Hybrid On-Policy Distillation}
\label{sec:hybrid-distillation}
\label{sec:mm-initialization}
In the multimodal backbone, we find that applying the same distillation objective to both modalities does not preserve visual fidelity and audio quality simultaneously. 
Applying DMD~\cite{yin2024dmd} to both modalities preserves
visual fidelity but introduces background noise into audio,
while applying MMD~\cite{salimans2024mmd} preserves audio
quality but causes visual flicker
(Figure~\ref{fig:dmd-mmd-failure}).
Motivated by these observations, we formulate audio and video
updates within a unified conditional moment framework, using
different noisy state constructions for the two modalities.

\noindent \textbf{Conditional moment matching.}
Let $G_\theta$ denote the shared denoising network underlying
$p_\theta$, $T$ the frozen teacher, and $A_\phi$ a trainable
auxiliary model.
We use $c$ to denote the task inputs, text prompt, retained
history, and available plan conditions.
At sampled denoising timesteps $t=(t_m)_{m\in\mathcal M}$,
the student takes the noisy state $Z_t$ and conditions $c$ as input.
For each output modality $m\in\mathcal M\subseteq\{v,a\}$,
it predicts the clean latent
$X_g^m=G_\theta^m(Z_t,t,c)$, where $v$ and $a$ denote
video and audio, respectively.

\begin{figure*}[!t]
  \centering
  \includegraphics[width=1.0\linewidth]{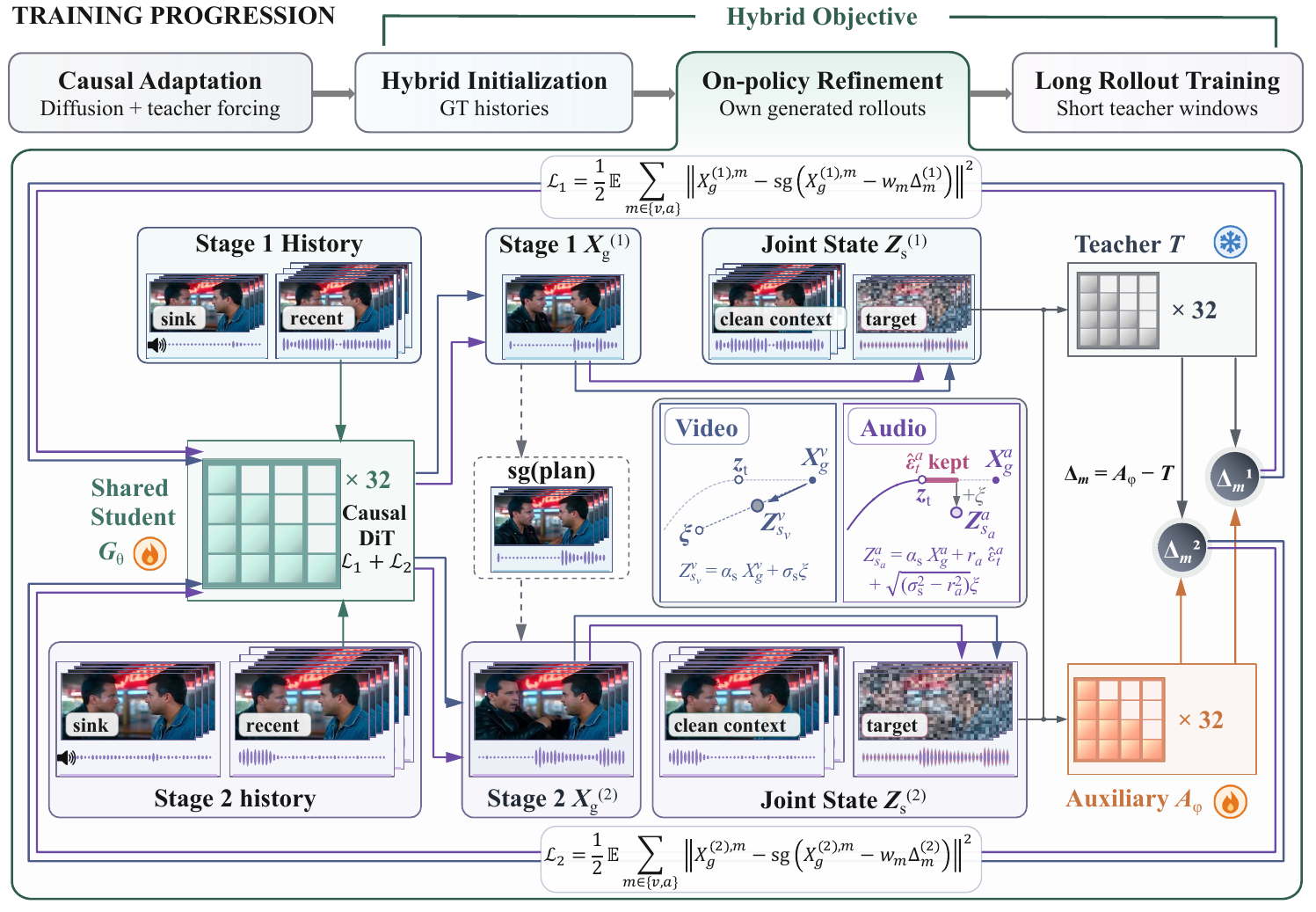}
\caption{\textbf{Hybrid distillation of the shared planning and synthesis model.} Losses from both stages update the shared student through
a hybrid objective with modality-specific noisy states.
The top row summarizes the training progression.
$\operatorname{sg}$ denotes stop-gradient.}
    \label{fig:hybrid-distillation}
\end{figure*}

We express independent re-noising and posterior sampling
through a unified noisy state construction:
\begingroup
\small
\begin{equation}
    Z_{s_m}^{m}
    = \alpha_{s_m}^{m}X_g^{m}
    + r_m\widehat{\epsilon}_t^{m}
    + \sqrt{(\sigma_{s_m}^{m})^2-r_m^2}\,\xi^{m},
    \quad \xi^{m}\sim\mathcal N(0,I),
    \label{eq:hybrid-evaluation-state}
\end{equation}
\endgroup
where $s_m$ is the noise level used to construct $Z_{s_m}^m$, $\alpha$ and $\sigma$ are the signal
and noise scales.
The coefficient $r_m$ determines how much of the predicted
residual $\widehat\epsilon_t^m$ is retained, and $\xi^m$
is fresh Gaussian noise independent of the student input
and the noise drawn for the other modality.
We define the residual and choose the coefficient for each modality as:
\begin{equation}
    \widehat\epsilon_t^m
    =\frac{Z_{t_m}^m-\alpha_{t_m}^m X_g^m}{\sigma_{t_m}^m},
    \quad
    r_m=
    \begin{cases}
        0, & m=v,\\[3pt]
        \dfrac{\alpha_{t_m}^{m}(\sigma_{s_m}^{m})^2}
        {\alpha_{s_m}^{m}\sigma_{t_m}^{m}}, & m=a.
    \end{cases}
    \label{eq:hybrid-posterior-coefficient}
\end{equation}
Here, $t_m$ denotes the timestep of the student input
$Z_{t_m}^m$, with $s_m<t_m$ for the audio posterior construction.
Thus, $r_m$ is determined by the modality, noise schedule,
and noise levels.
The resulting noisy states form the joint input
$Z_s=(Z_{s_m}^m)_{m\in\mathcal M}$, with
$s=(s_m)_{m\in\mathcal M}$.
The auxiliary is trained to predict detached student outputs
$X_g^m$ from $(Z_s,s,c)$, estimating the generated
conditional moments.
We jointly distill the active modalities using:
\begin{equation}
    \mathcal L_{\mathrm{hybrid}}
    =
    \frac12\mathbb E
    \sum_{m\in\mathcal M}
    \left\|
        X_g^m
        -
        \operatorname{sg}\!\left(
            X_g^m-w_m\widehat\Delta_m
        \right)
    \right\|_2^2,
    \label{eq:hybrid-student-loss}
\end{equation}
where $\widehat\Delta_m=A_\phi^m(Z_s,s,c)-T^m(Z_s,s,c)$
is the conditional moment correction, and
$\operatorname{sg}$ denotes stop-gradient.
The detached weight $w_m$ controls modality weighting and correction normalization.
Both models receive the joint audio--visual state, allowing
each modality's correction to depend on the other.
Appendix~\ref{app:udm-formulation} derives the connections
of the video and audio updates to DMD~\cite{yin2024dmd}
and MMD~\cite{salimans2024mmd}, respectively.

\noindent \textbf{Joint distillation of planning and synthesis.}
We first optimize the hybrid objective with ground-truth histories, alternating between planning and synthesis to initialize few-step generation.
Following on-policy distillation in language
models~\cite{agarwal2024onpolicy}, we refine both stages
on their own generated rollouts~\cite{huang2025selfforcing}.
To align supervision with the student's generation context,
the causal teacher and auxiliary for synthesis use the
same generated history and completed plan conditions
available to the student~\cite{bandyopadhyay2026context}.
Following~\cite{lu2026raven,zhuang2026selfgradientforcing},
we generate rollouts without gradients.
We then recompute student predictions at sampled denoising
steps and history KV representations with gradients,
allowing later chunk losses to train history encoding.
Within each on-policy student update, both stage losses
contribute gradients to the shared parameters:
\begin{equation}
    \mathcal L_G
    =
    \mathcal L_{\mathrm{hybrid}}^{(1)}
    +
    \mathcal L_{\mathrm{hybrid}}^{(2)},
    \label{eq:joint-stage-distillation}
\end{equation}
where $(1)$ and $(2)$ denote planning and synthesis,
respectively, and each loss includes only the output
modalities generated by its stage and task.

\section{Long Rollout Training and Distributed Streaming Inference}
\label{sec:execution}

We extend the distilled model from Section~\ref{sec:training}
to long streams through rollout training and distributed inference.
\subsection{Agentic Long-Form Prompt Construction}
\label{sec:long-form-data}
\label{app:long-form-data}
Long rollout training uses temporally aligned prompt sequences
constructed from continuous source clips through our agentic workflow.
We reuse structured visual captions, including those generated
with Qwen3-VL~\cite{qwenteamqwen}, and share the same visual
description across all segments of each sequence.
Sound descriptions, transcripts, and phonemes are aligned
with each segment's time interval.

Silero VAD~\cite{silero2024vad} checks speech continuity
throughout the source window.
In the initial segment, MediaPipe~\cite{lugaresi2019mediapipe}
assesses face and mouth geometry, while
FaceOcc~\cite{yin2022faceocc} flags occlusion risks.
The agent uses these outputs to identify samples requiring
further review and verifies that the annotations match
the source content and segment times.
The resulting prompt bank contains 7,185 sequences,
each comprising six temporally aligned segments.

\subsection{Long Rollout Training}
\label{sec:long-rollout-training}

Using these prompt sequences, we extend on-policy refinement
to long rollouts, in which both stages continue from their
own generated histories.
The planner continuously supplies completed plans to synthesis
through \textit{Training-Aligned Rolling Guidance}, and each
stage uses the prompt segment corresponding to its current
media time.
To match streaming inference, these rollouts use the same
plan visibility, history retention, and \textit{Plan-Aligned RoPE} described in Sections~\ref{sec:streaming-planning-synthesis} and~\ref{sec:plan-aligned-rope}.
Retained history is refreshed when the plan window or prompt
segment changes~\cite{yang2025longlive}.

Because the teacher supports only a limited sequence length,
we supervise the long rollouts through short temporal
windows~\cite{yang2025longlive,bandyopadhyay2026context}.
Within each window, the teacher and auxiliary receive the
same conditioning to compute the hybrid updates defined
in Section~\ref{sec:training}.

\subsection{Distributed Streaming Inference}
\label{sec:distributed-runtime}
\label{sec:realtime-execution}

Planning and synthesis have different computational demands,
with detailed video synthesis requiring more computation
than compact planning.
We allocate GPU resources according to these workloads.
With two GPUs, planning and synthesis each run on a separate
device.
With more GPUs, we parallelize synthesis across additional
devices while keeping planning on its own GPU.
We use tensor parallelism~\cite{shoeybi2020megatronlm} for attention and dense layers, and expert parallelism~\cite{lepikhin2020gshard} for mixture-of-experts layers.
We pipeline planning, synthesis, and decoding: while synthesis generates the current video chunk, planning prepares future guidance and the decoder processes completed chunks, allowing generation and output delivery to proceed concurrently.


\section{Experiments}
\label{sec:experiments}

\subsection{Experimental Setup}
\label{sec:experimental-setup}
\label{app:evaluation-details}

\noindent \textbf{Implementation details.}
Plan2Stream uses a multimodal MoE backbone with 13B total
parameters and approximately 3B active parameters per token,
jointly trained across eight tasks with shared weights.
Both stages use four denoising steps per chunk.
Planning generates $8/3$ second chunks at 12 fps and half
the output width and height, while synthesis generates
$2/3$ second chunks at 24 fps.
We report quality at $960\times544$, with additional
$640\times352$ results in Appendix~\ref{app:quality-360p}.
Training uses 32 NVIDIA H200 GPUs, with ground-truth clips
from an internal dataset for causal adaptation and hybrid
initialization.
Inference experiments are conducted on NVIDIA H100 GPUs.
Detailed training and streaming configurations are provided
in Appendix~\ref{app:training-details}.

\noindent \textbf{Baselines.}
For joint audio--video generation, we compare with
OmniForcing~\cite{su2026omniforcing}, TaoMate~\cite{gan2026taomate},
LTX-2.5~\cite{hacohen2026ltx2}, and Ovi 1.1~\cite{low2025ovi}.
Audio-conditioned video baselines include LTX-2.5,
LongCat-Video-Avatar 1.5~\cite{meituan2026longcatavatar},
OmniAvatar~\cite{gan2025omniavatar}, Hallo3~\cite{cui2025hallo3},
and LiveAvatar~\cite{huang2026liveavatar}.
Long audio--video comparisons use TaoMate for T2AV,
LTX-2.5 for IT2AV, and LiveAvatar for ITA2V.
For video-only generation, T2V baselines are
LongLive-2.0~\cite{chen2026longlive2},
Helios-Distilled~\cite{yuan2026helios},
Rolling Forcing~\cite{liu2025rolling}, and Self Gradient
Forcing (SGF)~\cite{zhuang2026selfgradientforcing}.
IT2V baselines are Helios-Distilled,
CMD~\cite{bandyopadhyay2026context}, and SGF.
We evaluate each baseline on its supported tasks and specify
the model version in the corresponding table.

\noindent \textbf{Metrics.}
For short clips and related ablations, FVD~\cite{unterthiner2019fvd}
and FAD~\cite{kilgour2019fad} measure distances between generated
and reference video and audio feature distributions, respectively.
Q-Align~\cite{wu2023qalign} provides image quality (IQA)
and aesthetic (ASE) scores.
CLIP~\cite{radford2021clip} and CLAP~\cite{wu2023clap} measure
visual--text and audio--text consistency, with all methods
using the same evaluation descriptions.
CSIM uses ArcFace~\cite{deng2019arcface} for identity preservation,
while Sync-C/D use SyncNet~\cite{chung2016syncnet}
for audio--video synchronization.
FAD and CLAP are reported only for generated audio,
and Sync-C/D only for samples with valid face tracks.
For long audio--video generation, we follow
StreamAV-Bench~\cite{liu2026streamavbench}, reporting
quality (VQ/AQ), audio--video alignment and synchronization
(AV Align/AVSync), subject/background consistency (SC/BC),
and quality drift (VQ-D/AQ-D).
Visual/audio instruction following (VIF/AIF) is evaluated
only on the original benchmark prompts.
For video-only generation, we use VBench~\cite{huang2023vbench}
for T2V and VBench-I2V~\cite{huang2024vbenchpp} for IT2V.
We report aggregate and task-specific scores alongside
subject consistency (SC), background consistency (BC),
motion smoothness (MS), and dynamic degree (DD).
Runtime is measured by end-to-end throughput (FPS) and first-output latency.

\subsection{Generation Quality Across Tasks}
\label{sec:multitask-quality}
\label{app:generation-quality}
\label{app:short-av-quality}

We first evaluate short-clip generation for T2AV, IT2AV, TA2V,
and ITA2V on 100 HDTF~\cite{zhang2021flow} source samples,
providing the inputs required by each task.
Outputs are 10 seconds long, except for OmniForcing, which
uses its default 5-second configuration.
Among the 10-second outputs in
Table~\ref{tab:audio-conditioned-video-quality}, Plan2Stream
achieves the lowest FVD for T2AV, IT2AV, and TA2V, and the
lowest FAD for both tasks that generate audio.
For ITA2V, it achieves the highest IQA, ASE, and identity
similarity.
\begin{table}[H]
    \centering
    \caption{\textbf{Video and audio--video generation at 10 seconds}.
We evaluate on 100 HDTF samples~\cite{zhang2021flow}.
T, I, and A denote text, reference images, and audio inputs.
Plan2Stream generates at $960\times544$, with $640\times352$
results in Appendix~\ref{app:quality-360p}.
OmniForcing\textsuperscript{*} uses 5-s clips, the maximum
duration supported by its default configuration.
Params lists total parameters in billions, with Plan2Stream's
approximately 3B active parameters per token in parentheses.
Bold and underlined values mark the best and second-best results
among 10-second outputs within each task.}
    \label{tab:audio-conditioned-video-quality}
    \label{tab:av-quality}
    \label{tab:speech-av-quality}
    \fontsize{8}{9.5}\selectfont
    \setlength{\tabcolsep}{2pt}
    \renewcommand{\arraystretch}{1.12}
    \begin{tabularx}{\linewidth}{@{}ll>{\raggedright\arraybackslash}Xcccccccccc@{}}
        \toprule
        \multirow{2}{*}{\textbf{Task}} & \multirow{2}{*}{\textbf{Inputs}} & \multirow{2}{*}{\textbf{Method}} & \multirow{2}{*}{\makecell{Params.\\(B)}}
        & \multicolumn{4}{c}{\textbf{AV-Quality}}
        & \multicolumn{2}{c}{\textbf{AV Consistency}}
        & \makecell{\textbf{Identity}\\\textbf{Preservation}}
        & \multicolumn{2}{c}{\textbf{AV-Synchrony}} \\
        \cmidrule(lr){5-8}\cmidrule(lr){9-10}\cmidrule(lr){11-11}\cmidrule(l){12-13}
        & & & & FVD$\downarrow$ & FAD$\downarrow$ & IQA$\uparrow$ & ASE$\uparrow$ & CLIP$\uparrow$ & CLAP$\uparrow$ & CSIM$\uparrow$ & Sync-C$\uparrow$ & Sync-D$\downarrow$ \\
        \midrule
& & OmniForcing\textsuperscript{*}~\cite{su2026omniforcing} & 19 & 1193.11 & 21.90 & 4.77 & 3.28 & 0.31 & 0.11 & \textemdash & 0.43 & 12.35 \\
         &  & TaoMate~\cite{gan2026taomate} & 22 & 1518.17 & 21.91 & 3.50 & 2.25 & 0.31 & \underline{0.35} & \textemdash & 1.32 & \underline{6.03} \\
         &  & LTX-2.5 (Distilled)~\cite{hacohen2026ltx2} & 22 & 625.42 & 14.54 & \underline{4.73} & \underline{3.05} & 0.30 & 0.28 & \textemdash & 4.37 & 6.22 \\
         &  & Ovi 1.1~\cite{low2025ovi} & 12 & \underline{453.93} & \underline{13.50} & 4.38 & 2.71 & \underline{0.31} & 0.33 & \textemdash & \underline{4.44} & 6.93 \\
        \cmidrule(l){3-13}
\rowcolor[RGB]{237,246,253}
\multirow{-5}{*}{T2AV} & \multirow{-5}{*}{T} & \textbf{Plan2Stream} & 13 (3) & \textbf{449.58} & \textbf{12.24} & \textbf{4.99} & \textbf{3.53} & \textbf{0.32} & \textbf{0.37} & \textemdash & \textbf{4.77} & \textbf{5.25}\\
        \midrule
& & LTX-2.5 (Distilled)~\cite{hacohen2026ltx2} & 22 & 164.85 & 6.74 & \underline{4.13} & \underline{2.67} & \underline{0.29} & 0.38 & 0.80 & \textbf{7.67} & \underline{5.43} \\
         &  & Ovi 1.1~\cite{low2025ovi} & 12 & \underline{144.86} & \underline{5.36} & 4.05 & 2.57 & \underline{0.29} & \textbf{0.42} & \underline{0.82} & 6.74 & 6.73 \\
        \cmidrule(l){3-13}
\rowcolor[RGB]{237,246,253}
\multirow{-3}{*}{IT2AV} & \multirow{-3}{*}{T+I} & \textbf{Plan2Stream} & 13 (3) & \textbf{144.36} & \textbf{4.27} & \textbf{4.30} & \textbf{2.74} & \textbf{0.30} & \underline{0.39} & \textbf{0.89} & \underline{7.33} & \textbf{5.19} \\
        \midrule
& & LTX-2.5 (Dev + Distilled LoRA)~\cite{hacohen2026ltx2} & 22 & \underline{374.50} & \textemdash & 4.81 & 3.02 & \textbf{0.30} & \textemdash & \textemdash & 7.42 & \underline{8.39} \\
         &  & LongCat-Video-Avatar 1.5~\cite{meituan2026longcatavatar} & 16 & 876.04 & \textemdash & \underline{4.96} & \textbf{3.75} & \underline{0.29} & \textemdash & \textemdash & \underline{9.27} & 9.07 \\
        \cmidrule(l){3-13}
\rowcolor[RGB]{237,246,253}
\multirow{-3}{*}{TA2V} & \multirow{-3}{*}{T+A} & \textbf{Plan2Stream} & 13 (3) & \textbf{338.36} & \textemdash & \textbf{4.98} & \underline{3.55} & \textbf{0.30} & \textemdash & \textemdash & \textbf{9.31} & \textbf{8.14} \\
        \midrule
& & OmniAvatar~\cite{gan2025omniavatar} & 14 & 89.76 & \textemdash & 4.03 & 2.55 & \underline{0.29} & \textemdash & \underline{0.86} & 7.86 & 7.98 \\
         &  & Hallo3~\cite{cui2025hallo3} & 5 & 127.92 & \textemdash & 3.88 & 2.41 & \textbf{0.30} & \textemdash & 0.83 & 7.38 & 8.37 \\
         &  & LTX-2.5 (Dev + Distilled LoRA)~\cite{hacohen2026ltx2} & 22 & \textbf{82.89} & \textemdash & \underline{4.32} & 2.74 & \underline{0.29} & \textemdash & 0.82 & \underline{8.85} & \textbf{6.89} \\
         &  & LiveAvatar~\cite{huang2026liveavatar} & 14 & 122.45 & \textemdash & 4.15 & 2.63 & 0.28 & \textemdash & \underline{0.86} & 7.35 & 8.42 \\
         &  & LongCat-Video-Avatar 1.5~\cite{meituan2026longcatavatar} & 16 & 196.21 & \textemdash & 4.25 & \underline{2.80} & \underline{0.29} & \textemdash & 0.81 & 8.34 & 7.16 \\
        \cmidrule(l){3-13}
\rowcolor[RGB]{237,246,253}
\multirow{-6}{*}{ITA2V} & \multirow{-6}{*}{T+I+A} & \textbf{Plan2Stream} & 13 (3) & \underline{83.83} & \textemdash & \textbf{4.41} & \textbf{2.95} & \underline{0.29} & \textemdash & \textbf{0.88} & \textbf{8.89} & \underline{7.04} \\
        \bottomrule
    \end{tabularx}
\end{table}

\subsection{Long-Sequence Generation}
\label{sec:long-horizon-evaluation}

\subsubsection{Long Audio--Video Generation}
\label{sec:long-av-generation}
\label{app:long-av-180}

We evaluate long audio--video generation on the Progressive track of StreamAV-Bench and 100 custom prompts constructed using the same procedure in Section~\ref{sec:long-form-data}.
Table~\ref{tab:long-av-60} reports 60-second results across
supported task settings.
On StreamAV-Bench, Plan2Stream improves VQ/AQ over TaoMate
from 2.24/1.51 to 3.39/2.96.
On our prompts, it improves quality over
TaoMate for T2AV and LTX-2.5 for IT2AV, while achieving
similar visual quality and lower synchronization error than
LiveAvatar for ITA2V.
In the T2AV and ITA2V examples of
Figures~\ref{fig:long-qualitative}--\ref{fig:long-qualitative-3},
Plan2Stream retains varied gestures and stable scene structure,
with fewer visible hand and background artifacts than TaoMate
and LiveAvatar.
TaoMate repeats background people and blurs faces under camera
motion, while LiveAvatar produces ghosted heads and transient
extra hands.

\begin{table}[htbp]
    \centering
    \caption{\textbf{Audio--video generation at 60 seconds.} We report results on StreamAV-Bench Progressive cases and 100 prompts constructed by our pipeline. Params. reports total parameters in billions, with Plan2Stream's approximately 3B active parameters per token in parentheses. Bold and underlined indicate the best and second-best results.}
    \label{tab:long-av-60}
    \label{tab:long-comparison-plan}
    \fontsize{8}{9.5}\selectfont
    \setlength{\tabcolsep}{2pt}
    \renewcommand{\arraystretch}{1.13}
    \begin{tabularx}{\linewidth}{@{}lllc*{10}{>{\centering\arraybackslash}X}@{}}
        \toprule
        \multirow{2}{*}{\textbf{Task}}
        & \multirow{2}{*}{\textbf{Inputs}}
        & \multirow{2}{*}{\textbf{Method}}
        & \multirow{2}{*}{\makecell{Params.\\(B)}}
        & \multicolumn{2}{c}{\textbf{Quality}}
        & \multicolumn{2}{c}{\textbf{AV Alignment}}
        & \multicolumn{2}{c}{\textbf{Instruction}}
        & \multicolumn{2}{c}{\textbf{Consistency}}
        & \multicolumn{2}{c}{\textbf{Quality Drift}} \\
        \cmidrule(lr){5-6}\cmidrule(lr){7-8}\cmidrule(lr){9-10}\cmidrule(lr){11-12}\cmidrule(l){13-14}
        & & & & VQ$\uparrow$ & AQ$\uparrow$
        & \makecell{AV\\Align$\uparrow$} & \makecell{AV\\Sync$\downarrow$}
        & VIF$\uparrow$ & AIF$\uparrow$
        & SC$\uparrow$ & BC$\uparrow$
        & VQ-D$\downarrow$ & AQ-D$\downarrow$ \\
        \midrule
        \multicolumn{14}{@{}l}{\textit{StreamAV-Bench prompts}} \\
        \addlinespace[2pt]
        T2AV & T & TaoMate~\cite{gan2026taomate} & 22 & 2.24 & 1.51 & 0.178 & 1.231 & 3.09 & 1.34 & 0.970 & 0.963 & 0.49 & 0.36  \\  
\rowcolor[RGB]{237,246,253}
        T2AV & T & \textbf{Plan2Stream} & 13 (3) & \textbf{3.39} & \textbf{2.96} & \textbf{0.356} & \textbf{0.665} & \textbf{3.54} & \textbf{2.95} & \textbf{0.981} & \textbf{0.966} & \textbf{0.49} & \textbf{0.35}  \\  
        \midrule
        \multicolumn{14}{@{}l}{\textit{Our prompts}} \\
        \addlinespace[2pt]
        T2AV & T & TaoMate~\cite{gan2026taomate} & 22 & 4.09 & 2.84 & 0.231 & 0.051 & \textemdash & \textemdash & 0.977 & 0.963 & 0.85 & 1.06  \\  
        IT2AV & T+I & LTX-2.5 (Distilled)~\cite{hacohen2026ltx2} & 22 & 4.03 & 3.13 & 0.335 & 0.045 & \textemdash & \textemdash & 0.970 & 0.960 & 0.76 & 1.30  \\  
        ITA2V & T+I+A & LiveAvatar~\cite{huang2026liveavatar} & 14 & 4.29 & \textemdash & 0.371 & 0.201 & \textemdash & \textemdash & 0.983 & 0.967 & 0.71 & \textemdash  \\  
        \addlinespace[2pt]
        \rowcolor[RGB]{237,246,253}
        T2AV & T &  &  & \textbf{4.43} & 3.37 & 0.327 & \underline{0.030} & \textemdash & \textemdash & \underline{0.985} & \textbf{0.973} & \underline{0.61} & 0.42  \\  
        \rowcolor[RGB]{237,246,253}
        IT2AV & T+I &  &  & 4.30 & 3.38 & 0.377 & \textbf{0.025} & \textemdash & \textemdash & 0.984 & 0.970 & 0.67 & 0.44  \\  
        \rowcolor[RGB]{237,246,253}
        TA2V & T+A &  &  & \underline{4.41} & \textemdash & \underline{0.382} & 0.040 & \textemdash & \textemdash & \textbf{0.986} & \underline{0.972} & \textbf{0.57} & \textemdash  \\  
        \rowcolor[RGB]{237,246,253}
        ITA2V & T+I+A &  &  & 4.30 & \textemdash & 0.373 & 0.043 & \textemdash & \textemdash & 0.985 & 0.970 & 0.71 & \textemdash  \\  
        \rowcolor[RGB]{237,246,253}
        TA2AV & T+A &  &  & 4.31 & \textbf{4.26} & \textbf{0.386} & 0.036 & \textemdash & \textemdash & 0.981 & 0.967 & 0.61 & \underline{0.40}  \\  
        \rowcolor[RGB]{237,246,253}
        ITA2AV & T+I+A & \multirow{-6}{*}{\textbf{Plan2Stream}} & \multirow{-6}{*}{13 (3)} & 4.15 & \underline{4.19} & 0.371 & 0.036 & \textemdash & \textemdash & 0.980 & 0.964 & 0.63 & \textbf{0.37}  \\  
        \bottomrule
    \end{tabularx}
    \par
\end{table}

We further evaluate T2AV at 180 seconds using the same
prompt sets (Table~\ref{tab:long-av-180}).
Plan2Stream improves visual quality, audio quality, and
audio--video synchronization over TaoMate on both prompt sets.
On our prompts, it improves VQ from 3.50 to 4.19 and AQ
from 2.76 to 3.36, while reducing visual and audio quality drift.
\begin{table}[H]
    \centering
    \caption{\textbf{Text-to-audio--video generation at 180 seconds (T2AV).} We compare TaoMate and Plan2Stream on the same two prompt sets as Table~\ref{tab:long-av-60}.}
    \label{tab:long-av-180}
    \fontsize{8}{9.5}\selectfont
    \setlength{\tabcolsep}{2pt}
    \renewcommand{\arraystretch}{1.13}
    \begin{tabularx}{\linewidth}{@{}l*{10}{>{\centering\arraybackslash}X}@{}}
        \toprule
        \multirow{2}{*}{\textbf{Method}}
        & \multicolumn{2}{c}{\textbf{Quality}}
        & \multicolumn{2}{c}{\textbf{AV Alignment}}
        & \multicolumn{2}{c}{\textbf{Instruction}}
        & \multicolumn{2}{c}{\textbf{Consistency}}
        & \multicolumn{2}{c}{\textbf{Quality Drift}} \\
        \cmidrule(lr){2-3}\cmidrule(lr){4-5}\cmidrule(lr){6-7}\cmidrule(lr){8-9}\cmidrule(l){10-11}
        & VQ$\uparrow$ & AQ$\uparrow$
        & \makecell{AV\\Align$\uparrow$} & \makecell{AV\\Sync$\downarrow$}
        & VIF$\uparrow$ & AIF$\uparrow$
        & SC$\uparrow$ & BC$\uparrow$
        & VQ-D$\downarrow$ & AQ-D$\downarrow$ \\
        \midrule
        \multicolumn{11}{@{}l}{\textit{StreamAV-Bench prompts}} \\
        \addlinespace[2pt]
        TaoMate~\cite{gan2026taomate} & 2.16 & 1.44 & 0.243 & 1.229 & 3.04 & 1.77 & 0.963 & 0.962 & 0.44 & 0.41  \\  
\rowcolor[RGB]{237,246,253}
        \textbf{Plan2Stream} & \textbf{3.38} & \textbf{2.88} & \textbf{0.352} & \textbf{0.673} & \textbf{3.34} & \textbf{2.82} & \textbf{0.978} & \textbf{0.965} & \textbf{0.42} & \textbf{0.37}  \\  
        \midrule
        \multicolumn{11}{@{}l}{\textit{Our prompts}} \\
        \addlinespace[2pt]
        TaoMate~\cite{gan2026taomate} & 3.50 & 2.76 & 0.216 & 0.071 & \textemdash & \textemdash & 0.980 & 0.963 & 1.64 & 0.96  \\  
\rowcolor[RGB]{237,246,253}
        \textbf{Plan2Stream} & \textbf{4.19} & \textbf{3.36} & \textbf{0.368} & \textbf{0.037} & \textemdash & \textemdash & \textbf{0.986} & \textbf{0.973} & \textbf{0.72} & \textbf{0.47}  \\  
        \bottomrule
    \end{tabularx}
    \par\vspace{3pt}
\end{table}

\subsubsection{Long Video Generation}
\label{app:long-video-60}

\begin{figure*}[t]
  \centering
  \includegraphics[width=0.95\textwidth]{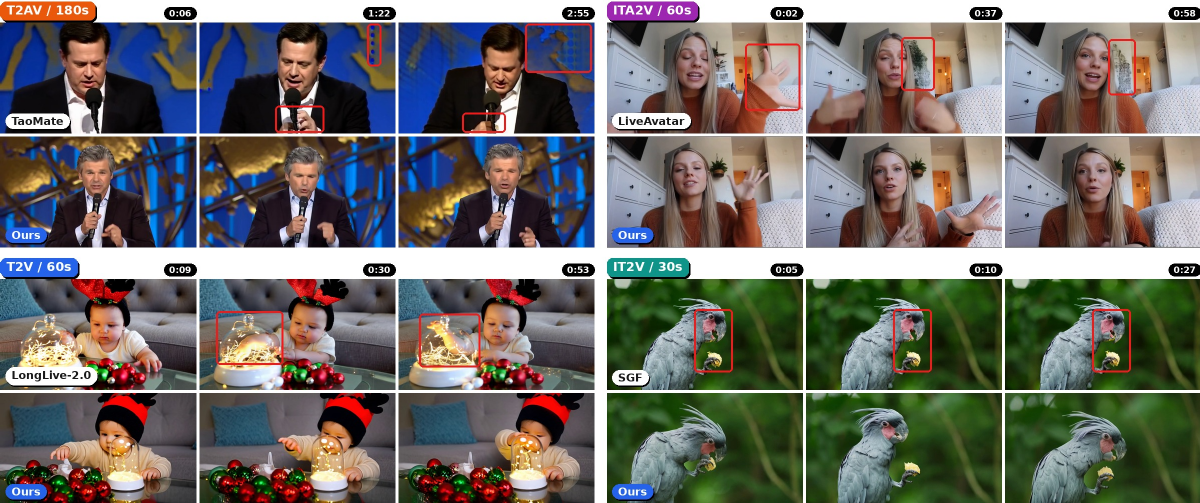}
  \caption{\textbf{Qualitative comparison on long-sequence generation.}
  In each block, the baseline is shown on top and Plan2Stream below:
  T2AV (180\,s) against TaoMate~\cite{gan2026taomate},
  ITA2V (60\,s) against LiveAvatar~\cite{huang2026liveavatar},
  T2V (60\,s) against LongLive-2.0~\cite{chen2026longlive2},
  and IT2V (30\,s) against SGF~\cite{zhuang2026selfgradientforcing}.
  Red boxes mark baseline artifacts and, for SGF, regions that remain nearly static across the sequence.}
  \label{fig:long-qualitative}
\end{figure*}

\begin{figure*}[t]
  \centering
  \includegraphics[width=0.95\textwidth]{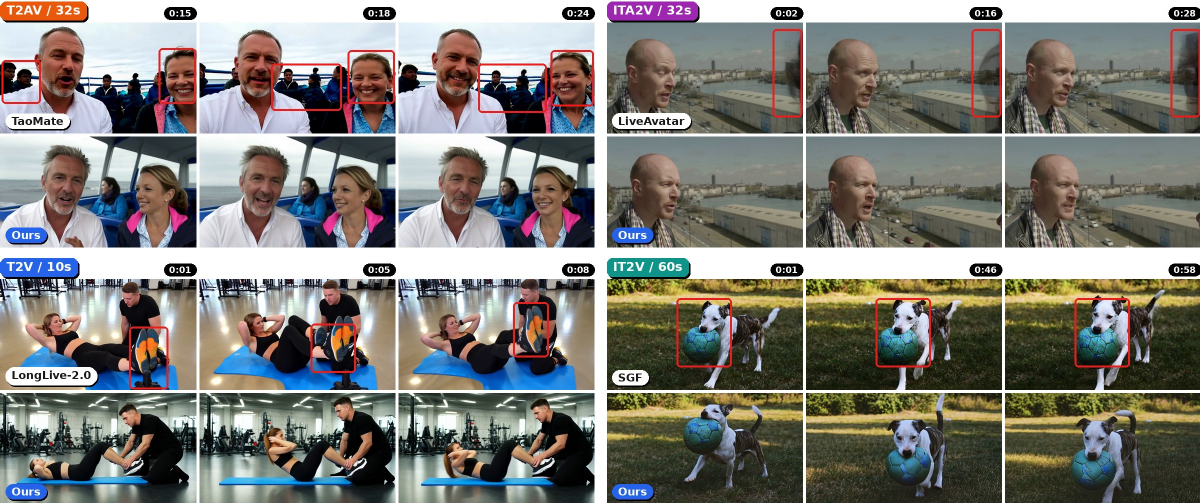}
  \caption{\textbf{Qualitative comparison on long-sequence generation.}
  In each block, the baseline is shown on top and Plan2Stream below:
  T2AV (32\,s) against TaoMate~\cite{gan2026taomate},
  ITA2V (32\,s) against LiveAvatar~\cite{huang2026liveavatar},
  T2V (10\,s) against LongLive-2.0~\cite{chen2026longlive2},
  and IT2V (60\,s) against SGF~\cite{zhuang2026selfgradientforcing}.
  Red boxes mark baseline artifacts and, for SGF, regions that remain nearly static across the sequence.}
  \label{fig:long-qualitative-2}
\end{figure*}

\begin{figure*}[t]
  \centering
  \includegraphics[width=0.95\textwidth]{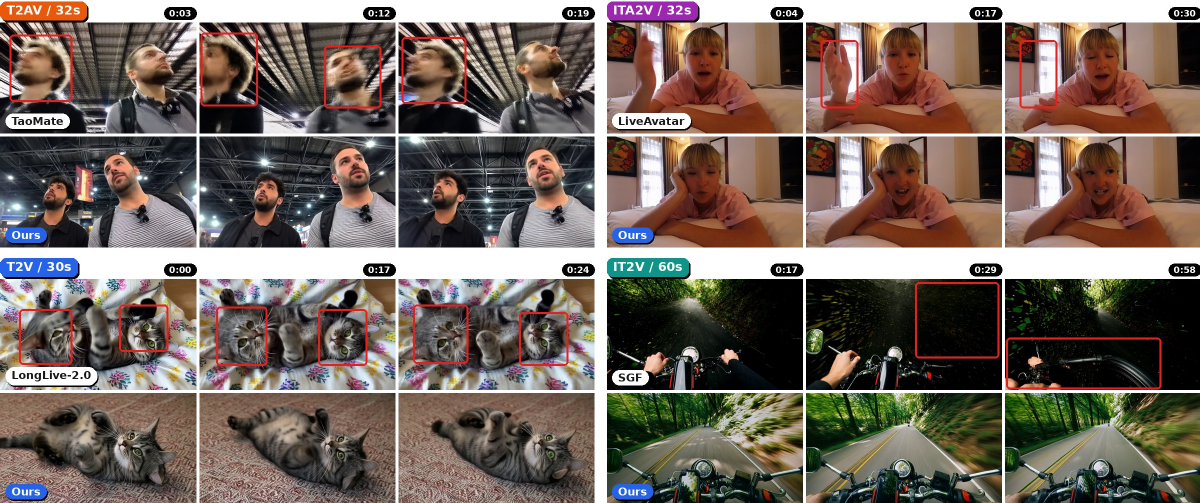}
  \caption{\textbf{Qualitative comparison on long-sequence generation.}
  In each block, the baseline is shown on top and Plan2Stream below:
  T2AV (32\,s) against TaoMate~\cite{gan2026taomate},
  ITA2V (32\,s) against LiveAvatar~\cite{huang2026liveavatar},
  T2V (30\,s) against LongLive-2.0~\cite{chen2026longlive2},
  and IT2V (60\,s) against SGF~\cite{zhuang2026selfgradientforcing}.
  Red boxes mark baseline artifacts.}
  \label{fig:long-qualitative-3}
\end{figure*}

We also evaluate video-only generation at 60 seconds using
VBench for T2V and VBench-I2V for IT2V
(Table~\ref{tab:video-quality}).
For T2V, Plan2Stream achieves the highest Semantic, Total,
subject consistency, and background consistency scores.
For IT2V, it achieves the highest Quality, I2V Subject,
and I2V Background scores.
These results indicate strong visual quality and temporal
consistency over long sequences, with faithful preservation
of reference-image content in IT2V.
Figures~\ref{fig:long-qualitative}--\ref{fig:long-qualitative-3}
show fewer object distortions than LongLive-2.0 for T2V, such as
duplicated heads and oversized limbs.
For IT2V, Plan2Stream produces more varied subject poses than SGF,
whose outputs either stay nearly static or degrade into dark.
Across all examples, Plan2Stream maintains consistent scene
appearance over the sampled frames.
\begin{table}[H]
    \centering
    \caption{\textbf{Video generation at 60 seconds.} T2V and IT2V use VBench prompts and VBench-I2V inputs, respectively.
SC, BC, MS, and DD denote subject consistency, background
consistency, motion smoothness, and dynamic degree. Bold and underlined values indicate the best and second-best results within each task.}
    \label{tab:video-quality}
    \footnotesize
    \setlength{\tabcolsep}{4pt}
    \renewcommand{\arraystretch}{1.1}
    \begin{tabularx}{\linewidth}{@{}ll*{7}{>{\centering\arraybackslash}X}@{}}
        \toprule
        \textbf{Task} & \textbf{Method} & \makecell{Quality\\Score$\uparrow$} & \makecell{Semantic\\Score$\uparrow$} & \makecell{Total\\Score$\uparrow$} & SC$\uparrow$ & BC$\uparrow$ & MS$\uparrow$ & DD$\uparrow$ \\
        \midrule
        \multirow{5}{*}{T2V} & LongLive-2.0~\cite{chen2026longlive2} & \textbf{84.35} & 65.44 & 80.57 & 97.73 & 96.74 & \textbf{98.99} & \underline{70.97} \\
        & Helios-Distilled~\cite{yuan2026helios} & 78.78 & 47.96 & 72.61 & 94.16 & 96.26 & 98.85 & 56.06 \\
        & Rolling Forcing~\cite{liu2025rolling} & 83.22 & \underline{69.06} & 80.39 & 98.31 & \underline{97.26} & 98.71 & 39.03 \\
        & Self Gradient Forcing~\cite{zhuang2026selfgradientforcing} & 84.31 & 67.35 & \underline{80.92} & \underline{98.47} & 96.39 & 98.41 & 58.89 \\
        \cmidrule(l){2-9}
        \rowcolor[RGB]{237,246,253}
        & \textbf{Plan2Stream} & \underline{84.34} & \textbf{76.21} & \textbf{82.71} & \textbf{98.54} & \textbf{97.43} & \underline{98.87} & \textbf{72.55} \\
        \midrule
        \textbf{Task} & \textbf{Method} & \makecell{Quality\\Score$\uparrow$} & \makecell{I2V\\Subject$\uparrow$} & \makecell{I2V\\Background$\uparrow$} & SC$\uparrow$ & BC$\uparrow$ & MS$\uparrow$ & DD$\uparrow$ \\
        \midrule
        \multirow{4}{*}{IT2V} & Helios-Distilled~\cite{yuan2026helios} & 74.58 & 93.07 & 94.33 & 96.16 & \textbf{97.22} & \underline{98.94} & 42.28 \\
        & CMD~\cite{bandyopadhyay2026context} & \underline{80.90} & 93.83 & 95.23 & 96.22 & 95.66 & 96.75 & \underline{84.34} \\
        & Self Gradient Forcing~\cite{zhuang2026selfgradientforcing} & 80.62 & \underline{96.76} & \underline{97.71} & \underline{97.74} & 96.14 & 98.61 & 57.02 \\
        \cmidrule(l){2-9}
        \rowcolor[RGB]{237,246,253}
        & \textbf{Plan2Stream} & \textbf{83.41} & \textbf{98.06} & \textbf{98.80} & \textbf{97.91} & \underline{96.96} & \textbf{98.96} & \textbf{85.14} \\
        \bottomrule
    \end{tabularx}
    \par\vspace{2pt}
\end{table}

\subsubsection{User Study}
\label{app:user-study-protocol}

To complement the automatic metrics, we conduct a blind
pairwise study comparing Plan2Stream with TaoMate for T2AV
and LiveAvatar for ITA2V.
Each task uses 30 independently selected cases, with matched
inputs and one 30-second video per method.
Twenty raters each evaluate 12 pairs per task, yielding
240 pairwise evaluations per task and 480 in total.
Method identities are hidden and presentation order is randomized.
Raters watch each pair sequentially with audio and select
a preferred output or a tie for video quality,
audio--video synchronization, and temporal consistency.
Audio quality is additionally evaluated for T2AV.

Table~\ref{tab:user-study} reports win/tie/loss percentages
for each task and criterion.
Plan2Stream is preferred to TaoMate for T2AV video and audio
quality in 66.7\% and 65.8\% of ratings, respectively.
For ITA2V, it is preferred to LiveAvatar for temporal
consistency in 65.8\% of ratings.
\begin{table}[H]
    \centering
    \caption{\textbf{Human preference comparison with other streaming methods on 30-second videos.} Across the 30 matched video pairs in each task, we collect
240 ratings per applicable criterion.
Entries report Plan2Stream's win/tie/loss percentages
against the corresponding baseline.}
    \label{tab:user-study}
    \footnotesize
    \setlength{\tabcolsep}{4pt}
    \renewcommand{\arraystretch}{1.15}
    \begin{tabularx}{\linewidth}{@{}ll*{4}{>{\centering\arraybackslash}X}@{}}
        \toprule
        \textbf{Task} & \textbf{Baseline} & \textbf{Video quality} & \textbf{Audio quality} & \textbf{AV-Synchrony} & \textbf{Temporal consistency} \\
        \midrule
        T2AV & TaoMate~\cite{gan2026taomate} & \textbf{66.7} / 6.7 / 26.7 & \textbf{65.8} / 7.5 / 26.7 & \textbf{50.8} / 20.8 / 28.3 & \textbf{52.5} / 18.3 / 29.2 \\
        ITA2V & LiveAvatar~\cite{huang2026liveavatar} & \textbf{45.8} / 12.5 / 41.7 & --- & \textbf{45.0} / 14.2 / 40.8 & \textbf{65.8} / 13.3 / 20.8 \\
        \bottomrule
    \end{tabularx}
\end{table}

\subsection{Real-Time Performance}
\label{sec:runtime-evaluation}

Table~\ref{tab:ablation-runtime} shows that overlapping
planning, synthesis, and decoding improves end-to-end throughput
and reduces first-output latency under both GPU budgets.
With four GPUs, these overlaps increase throughput
from 10.75 to 19.82 FPS under equal allocation of the two stages.
Allocating resources according to stage workloads further
raises throughput to 24.12 FPS and reduces first-output
latency from 4.01 to 2.65 seconds, supporting the importance
of both concurrent execution and resource allocation.
Additional end-to-end results at $640\times352$ are reported in Appendix~\ref{app:runtime-performance}.

\begin{table}[!htbp]
    \centering
    \centering
\caption{\textbf{Streaming runtime analysis.} We compare the different overlap, and allocation within each budget by H100 GPUs.}
\label{tab:ablation-runtime}
\fontsize{8}{9.5}\selectfont
\setlength{\tabcolsep}{1.5pt}
\renewcommand{\arraystretch}{1.08}
\begin{tabularx}{\linewidth}{@{}c>{\raggedright\arraybackslash}Xcc@{}}
    \toprule
    \textbf{GPUs} & \textbf{Execution} & \makecell{\textbf{E2E}\\\textbf{FPS}$\uparrow$} & \makecell{\textbf{First}\\(s)$\downarrow$} \\
    \midrule
    \multirow{3}{*}{2} & Sequential & 7.53 & 6.58 \\
    & Stage overlap & 8.35 & 5.59 \\
    \cmidrule(l){2-4}
    \rowcolor[RGB]{237,246,253}
    & \textbf{Stage + decoding overlap} & 11.96 & 4.17 \\
    \midrule
    \multirow{4}{*}{4} & Sequential, fixed & 10.75 & 7.61 \\
    & Stage overlap, equal allocation & 13.23 & 6.40 \\
    & Stage + decoding overlap, equal allocation & 19.82 & 4.01 \\
    \cmidrule(l){2-4}
    \rowcolor[RGB]{237,246,253}
    & \textbf{Stage + decoding overlap, workload} & 24.12 & 2.65 \\
    \bottomrule
\end{tabularx}
\par\vspace{2pt}

\end{table}

\subsection{Ablation Studies}
\label{sec:ablation}
\label{sec:evaluation-protocol}
\label{app:additional-ablations}

\subsubsection{Hybrid Distillation}
\label{sec:ablation-hybrid}

Table~\ref{tab:ablation-hybrid} shows that hybrid distillation
retains the visual quality of uniform DMD while reducing
FAD from 7.52 to 4.04.
Compared with uniform MMD, it improves FVD from 491.74
to 428.63 while obtaining a similar FAD.
These results support using modality-specific objectives
to balance visual and audio quality.

\begin{table}[!htbp]
    \centering
\centering
\caption{\textbf{Effect of modality-specific distillation objectives.}
We compare uniform DMD, uniform MMD, and our hybrid objective
for 10 second T2AV generation using our 100 prompts.}
\label{tab:ablation-hybrid}
\small
\setlength{\tabcolsep}{3pt}
\renewcommand{\arraystretch}{1.15}
\begin{tabularx}{\linewidth}{@{}>{\raggedright\arraybackslash}Xcccc@{}}
    \toprule
    Setting & FVD$\downarrow$ & FAD$\downarrow$ & IQA$\uparrow$ & ASE$\uparrow$ \\
    \midrule
    Uniform DMD & 432.18 & 7.52 & 4.42 & 3.01 \\
    Uniform MMD & 491.74 & 4.09 & 3.97 & 3.06 \\
    \rowcolor[RGB]{237,246,253}
    Hybrid distillation (ours) & 428.63 & 4.04 & 4.55 & 3.05  \\
    \bottomrule
\end{tabularx}

\end{table}

\subsubsection{Future Plan Guidance}
\label{sec:ablation-future-guidance}
\label{app:future-guidance-long}

Rolling guidance (Table~\ref{tab:ablation-future}) improves
FVD from 496.69 to 449.58 and Sync-D from 11.00 to 5.25
over no future guidance.
It achieves scores close to full-clip guidance while reducing
first output latency from 5.03 to 2.65 seconds.

\begin{table}[!htbp]
    \centering
\centering
\caption{\textbf{Effect of future plan guidance.}
We compare no future guidance, full video clip planning guidance, and our rolling
guidance using 100
HDTF prompts for 10 second T2AV generation.}
\label{tab:ablation-future}
\small
\setlength{\tabcolsep}{3pt}
\renewcommand{\arraystretch}{1.15}
\begin{tabularx}{\linewidth}{@{}>{\raggedright\arraybackslash}Xcccc@{}}
    \toprule
    Plan visibility & FVD$\downarrow$ & Sync-C$\uparrow$ & Sync-D$\downarrow$ & \shortstack{First \\output (s)$\downarrow$} \\
    \midrule
    W/o future guidance & 496.69 & 4.53 & 11.00 & 2.62 \\
    Full-clip guidance & 450.12 & 4.78 & 5.30 & 5.03\\
    \rowcolor[RGB]{237,246,253}
    Rolling guidance & 449.58 & 4.77 & 5.25 & 2.65 \\
    \bottomrule
\end{tabularx}

\end{table}

We extend this comparison to 180-second T2AV streams to
examine whether future plan guidance also benefits longer
generation.
Table~\ref{tab:ablation-future-guidance-long} shows similar
early VQ with and without future guidance (4.57 vs.\ 4.56),
while rolling guidance improves late VQ from 3.31 to 4.39
and reduces AVSync from 0.06 to 0.03.
These results indicate that future plan guidance helps
preserve visual quality and audio--video synchronization
during long generation.

\begin{table}[!htbp]
    \centering
\centering
\caption{\textbf{Effect of future plan guidance on 180-second generation.} We compare synthesis with and without future plan guidance for T2AV under otherwise identical settings. Early and late VQ measure quality over the first and last 30 seconds, respectively.}
\label{tab:ablation-future-guidance-long}
\small
\setlength{\tabcolsep}{3pt}
\renewcommand{\arraystretch}{1.15}
\begin{tabularx}{\linewidth}{@{}>{\raggedright\arraybackslash}Xccc@{}}
    \toprule
    Plan visibility & \makecell{Early\\VQ$\uparrow$} & \makecell{Late\\VQ$\uparrow$} & AVSync$\downarrow$ \\
    \midrule
    Wo future guidance & 4.56 & 3.31 & 0.06 \\
    \rowcolor[RGB]{237,246,253}
    Rolling guidance & 4.57 & 4.39 & 0.03 \\
    \bottomrule
\end{tabularx}

\end{table}

\subsubsection{Plan-Aligned RoPE}
\label{sec:ablation-rope}

All coordinate variants achieve similar early-sequence
quality, but their late-sequence quality differs substantially
(Table~\ref{tab:ablation-rope}).
Plan-Aligned RoPE retains a late VQ of 4.39, compared
with 1.57 using global coordinates, 1.61 without planning
translation, and 3.70 without synthesis sink coupling.
These ablations suggest both treatments help
limit quality degradation during long generation.

\begin{table}[!htbp]
    \centering
    \centering
\caption{\textbf{Effect of Plan-Aligned RoPE.} All variants generate 180-second streams from the same 100 inputs. Early and late VQ measure quality over the first and last 30 seconds.}
\label{tab:ablation-rope}
\small
\setlength{\tabcolsep}{3pt}
\renewcommand{\arraystretch}{1.15}
\begin{tabularx}{\linewidth}{@{}>{\raggedright\arraybackslash}Xccc@{}}
    \toprule
    Coordinate scheme & \makecell{Early\\VQ$\uparrow$} & \makecell{Late\\VQ$\uparrow$} & AVSync$\downarrow$ \\
    \midrule
    Global physical-time coordinates & 4.56 & 1.57 & 0.09 \\
    Without planning translation & 4.55 & 1.61 & 0.08 \\
    Without synthesis sink coupling & 4.57 & 3.70 & 0.05 \\
    \rowcolor[RGB]{237,246,253}
    Plan-Aligned RoPE & 4.57 & 4.39 & 0.03 \\
    \bottomrule
\end{tabularx}

\end{table}

\subsubsection{Planning and Synthesis Chunk Sizes}
\label{sec:ablation-chunk-sizes}
\label{app:chunk-size-ablation}

Table~\ref{tab:ablation-chunk-sizes} compares planning and synthesis
chunk sizes on 10-second clips.
Long planning with short synthesis obtains similar FVD to long
chunks in both stages (449.58 vs.\ 446.06), while reducing median
first-output latency from 5.99 to 2.65 seconds and increasing
end-to-end throughput from 17.10 to 24.12 FPS.
Compared with short chunks in both stages, it improves FVD and ASE,
with first-output latency increasing only from 2.59 to 2.65 seconds.
Its higher throughput than short/short comes from reducing
both the time synthesis spends waiting for plans and
repeated condition prefill.
These results support our choice of long planning chunks
and short synthesis chunks to balance generation quality,
output latency, and throughput.

\begin{table}[!htbp]
    \centering
    \centering
\caption{\textbf{Effect of planning and synthesis chunk sizes.}
Long chunks cover four times the duration of short chunks.
All settings generate 10-second clips from the same 100 HDTF prompts.
We report FVD, ASE, median first-output latency, and end-to-end FPS.}
\label{tab:ablation-chunk-sizes}
\footnotesize
\setlength{\tabcolsep}{2pt}
\renewcommand{\arraystretch}{1.15}
\begin{tabularx}{\linewidth}{@{}>{\hsize=0.9\hsize\linewidth=\hsize\centering\arraybackslash}X>{\hsize=1.05\hsize\linewidth=\hsize\centering\arraybackslash}X>{\hsize=0.9\hsize\linewidth=\hsize\centering\arraybackslash}X>{\hsize=0.8\hsize\linewidth=\hsize\centering\arraybackslash}X>{\hsize=1.1\hsize\linewidth=\hsize\centering\arraybackslash}X>{\hsize=1.25\hsize\linewidth=\hsize\centering\arraybackslash}X@{}}
    \toprule
    \makecell{Planner\\chunk} & \makecell{Synthesis\\chunk} & FVD$\downarrow$ & ASE$\uparrow$ & \makecell{First\\output (s)$\downarrow$} & \makecell{E2E\\FPS$\uparrow$} \\
    \midrule
    Short & Short & 494.90 & 3.18 & 2.59 & 20.33 \\
    Long & Long & 446.06 & 3.52 & 5.99 & 17.10 \\
    \rowcolor[RGB]{237,246,253}
    Long & Short & 449.58 & 3.53 & 2.65 & 24.12 \\
    \bottomrule
\end{tabularx}
\end{table}

\subsubsection{Training Progression}
\label{sec:ablation-training-progression}
\label{sec:ablation-long-rollout}

Table~\ref{tab:ablation-training-progression} compares the
50-step causally adapted model with four-step models after
initialization and short on-policy refinement.
Although initialization increases FVD and FAD, subsequent
on-policy refinement reduces them from 538.81 to 428.63
and from 6.01 to 4.04, respectively.
The refined four-step model outperforms the 50-step baseline
on all four metrics, supporting the benefit of training
on self-generated histories.

\begin{table}[!htbp]
    \centering
    \centering
    \caption{\textbf{Effect of training progression on 10-second generation.} We compare causal adaptation, initialization with ground-truth histories, and short on-policy refinement using our 100 prompts.}
    \label{tab:ablation-training-progression}
    \label{tab:ablation-long-rollout}
    \small
    \setlength{\tabcolsep}{3pt}
    \renewcommand{\arraystretch}{1.08}
    \begin{tabularx}{\linewidth}{@{}>{\raggedright\arraybackslash}Xcccc@{}}
        \toprule
        \textbf{Training setting} & FVD$\downarrow$ & FAD$\downarrow$ & IQA$\uparrow$ & ASE$\uparrow$ \\
        \midrule
        Causal adaptation (50 step) & 453.87 & 4.12 & 4.45 & 2.83 \\
        GT history initialization & 538.81 & 6.01 & 4.32 & 2.97 \\
        Short on-policy refinement & 428.63 & 4.04 & 4.55 & 3.05 \\
        \bottomrule
    \end{tabularx}

\end{table}

\section{Conclusion}
\label{sec:conclusion}
We presented Plan2Stream, a unified system for real-time video
and audio--video generation across eight tasks.
Concurrent planning supplies future guidance for the short synthesis chunks, combining longer-range
temporal modeling with low output latency.
Experiments show strong quality across tasks
for both short and long streams, alongside real-time hour-scale continuous audio--video generation.

\clearpage
\newpage
\bibliographystyle{sections/plan2stream-ieeetr}
\bibliography{paper}

\clearpage
\appendix

\numberwithin{equation}{section}

\section{Unified Conditional-Moment Formulation for Audio--Video Distillation}
\label{app:udm-formulation}
\label{sec:appendix}

We derive the noisy-state construction and conditional-moment updates used in
Section~\ref{sec:objective} and explain their connections to DMD and MMD.

\subsection{Notation and Assumptions}
\label{app:udm-notation}
Following the main paper, $m\in\mathcal M\subseteq\{v,a\}$ indexes the active
output modalities, and $c$ contains task inputs, prompts, retained history,
and available plan conditions. Let $Q_0(X_0\mid c)$ be the clean joint reference
distribution. Its noisy states satisfy
\begin{equation}
 Z_{t_m}^m=\alpha_{t_m}^mX_0^m+\sigma_{t_m}^m\epsilon_t^m,
 \qquad \epsilon_t^m\sim\Normal(0,I),
 \label{eq:udm-forward}
\end{equation}
where the noises are independent across modalities and of $X_0$ given $c$.
The clean audio and video may remain dependent. The student predicts clean latents $X_g^m$, from which
we compute the residual estimates $\widehat\epsilon_t^m$:
\begin{equation}
 X_g^m=G_\theta^m(Z_t,t,c),\qquad
 \widehat\epsilon_t^m=
 \frac{Z_{t_m}^m-\alpha_{t_m}^mX_g^m}{\sigma_{t_m}^m},
 \label{eq:udm-student}
\end{equation}
with $Z_t=(Z_{t_m}^m)_{m\in\mathcal M}$ and $t=(t_m)_{m\in\mathcal M}$.
The residual requires $\sigma_{t_m}^m>0$.
The timesteps $s=(s_m)_{m\in\mathcal M}$ specify the noisy state supplied to the
frozen teacher $T$ and trainable auxiliary $A_\phi$.

The pretrained teacher approximates the reference conditional mean:
$T^m(z,s,c)\approx\E_Q[X_0^m\mid Z_s=z,s,c]$.
The identities below hold in the ideal case of exact
conditional-moment estimates.
Besides, for a linear-flow schedule with $\alpha_{t_m}^m+\sigma_{t_m}^m=1$, a velocity
prediction $V_\theta^m$ under the convention $V^m=X_0^m-\epsilon_t^m$ gives:
\begin{equation}
 X_g^m=Z_{t_m}^m+\sigma_{t_m}^mV_\theta^m(Z_t,t,c).
 \label{eq:udm-flow-conversion}
\end{equation}
Throughout, $G_\theta^m$ denotes this converted clean prediction.

\subsection{Unified Noisy-State Construction}
\label{app:udm-noisy-state}
We use the same construction as in the main paper:
\begin{equation}
 Z_{s_m}^m=\alpha_{s_m}^mX_g^m+r_m\widehat\epsilon_t^m
 +\sqrt{(\sigma_{s_m}^m)^2-r_m^2}\,\xi^m,
 \qquad \xi^m\sim\Normal(0,I),
 \label{eq:udm-unified-kernel}
\end{equation}
where fresh noises are independent across modalities and of the student inputs.
The coefficients are:
\begin{equation}
 r_m=\begin{cases}
 0, & m=v,\\[3pt]
 \dfrac{\alpha_{t_m}^m(\sigma_{s_m}^m)^2}
       {\alpha_{s_m}^m\sigma_{t_m}^m}, & m=a.
 \end{cases}
 \label{eq:udm-markov-r}
\end{equation}
Thus video uses independent re-noising, while audio retains a
schedule-determined part of the predicted residual.
Unlike the fresh Gaussian noise $\xi^m$, the residual
$\widehat\epsilon_t^m$ is computed from the student input
and clean prediction.

\noindent \textbf{Deriving the audio coefficient.}
For this audio derivation, we fix $t,s,c$ and omit the
modality index for clarity.
Let $k=\alpha_t/\alpha_s$, with $s<t$,
$\alpha_s>0$, $\sigma_t>0$, $\alpha_t\geq0$, and a nonincreasing signal-to-noise ratio such that
$\sigma_t^2-k^2\sigma_s^2\geq0$. A Gaussian Markov process with the prescribed
forward marginals has:
\begin{equation}
 q(Z_s\mid X_0=x)=\Normal(\alpha_sx,\sigma_s^2I),\qquad
 q(Z_t\mid Z_s)=\Normal\!\left(kZ_s,
       (\sigma_t^2-k^2\sigma_s^2)I\right).
 \label{eq:udm-markov-forward-transition}
\end{equation}
The forward transition gives
$\operatorname{Cov}(Z_s,Z_t\mid X_0)=k\sigma_s^2I$.
Applying the Gaussian conditional distribution formula,
we obtain $q(Z_s\mid Z_t,X_0)$:
\begin{align}
 q(Z_s\mid Z_t,X_0=x)&=\Normal(\mu_{s\mid t,x},\nu_{s\mid t}I),
 \label{eq:udm-gaussian-posterior}\\
 \mu_{s\mid t,x}
 &=\alpha_sx+\frac{k\sigma_s^2}{\sigma_t^2}(Z_t-\alpha_tx)
   =\alpha_sx+r\,\frac{Z_t-\alpha_tx}{\sigma_t},\\
 \nu_{s\mid t}
 &=\sigma_s^2-\frac{k^2\sigma_s^4}{\sigma_t^2}
   =\sigma_s^2-r^2,
 \qquad r=\frac{\alpha_t\sigma_s^2}{\alpha_s\sigma_t}.
 \label{eq:udm-markov-posterior}
\end{align}
The schedule ensures $0\leq r\leq\sigma_s$.
Substituting the student prediction $X_g$ for $x$ gives
the audio construction in \eqref{eq:udm-unified-kernel}.

\noindent \textbf{Shared reference distribution across constructions.}
To characterize the reference distribution, draw
$X_0\sim Q_0(\cdot\mid c)$ and obtain $Z_t$ by forward
noising $X_0$ as in \eqref{eq:udm-forward}.
Applying the same construction with $X_0$ in place of
$X_g$ gives:
\begin{equation}
 Z_{s_m}^m=\alpha_{s_m}^mX_0^m+r_m\epsilon_t^m
 +\sqrt{(\sigma_{s_m}^m)^2-r_m^2}\,\xi^m.
 \label{eq:udm-reference-construction}
\end{equation}
For either coefficient choice, the two independent Gaussian
noise terms sum to a zero-mean Gaussian with covariance
$(\sigma_{s_m}^m)^2I$.
Independence across modalities then gives the joint
conditional density:
\begin{equation}
 Q(Z_s\mid X_0,s,c)=\prod_{m\in\mathcal M}
 \Normal\!\left(\alpha_{s_m}^mX_0^m,(\sigma_{s_m}^m)^2I\right).
 \label{eq:udm-reference-marginal}
\end{equation}
Since this conditional distribution does not depend on $r_m$,
both constructions yield the same joint reference distribution
of $(X_0,Z_s)$ under the same clean distribution $Q_0$.
They therefore share the resulting noisy distribution $Q_s$
of $Z_s$ and the reference conditional mean.
The student-induced distribution can still depend on $r_m$.

\subsection{Conditional-Moment Updates and Connections to DMD and MMD}
\label{app:udm-updates}
Let $P_\theta$ denote the joint distribution of student predictions
and the noisy states constructed by \eqref{eq:udm-unified-kernel},
with $P_\theta(z\mid s,c)$ denoting its noisy-state marginal density.
The auxiliary estimates the generated conditional moment,
while the teacher approximates the reference conditional mean:
\begin{equation}
 M_m(z,s,c)
 =\E_{P_\theta}[X_g^m\mid Z_s=z,s,c],
 \qquad
 T^m(z,s,c)
 \approx\E_Q[X_0^m\mid Z_s=z,s,c],
 \label{eq:udm-moments}
\end{equation}

\noindent \textbf{Auxiliary and student updates.}
With the student fixed, the auxiliary regression is:
\begin{equation}
 \mathcal L_A(\phi)=\frac12\E\sum_{m\in\mathcal M}
 \left\|A_\phi^m(\sg(Z_s),s,c)-\sg(X_g^m)\right\|_2^2.
 \label{eq:udm-aux-loss}
\end{equation}
For generated labels $X_g^m$ with finite second moments,
an auxiliary that can represent their conditional mean
minimizes the expected squared error at
$A_{\phi^*}^m(z,s,c)=M_m(z,s,c)$.
Because the auxiliary receives $(Z_s,s,c)$ but not $t$, this conditional mean
averages over the sampled input timesteps $t$.
Define
$\widehat\Delta_m=A_\phi^m(Z_s,s,c)-T^m(Z_s,s,c)$.
On student updates, the main paper objective is:
\begin{equation}
 \mathcal L_{\mathrm{hybrid}}
 =\frac12\E\sum_{m\in\mathcal M}
 \left\|X_g^m-\sg\!\left(X_g^m-w_m\widehat\Delta_m\right)\right\|_2^2.
 \label{eq:udm-detached-square}
\end{equation}
For each local update, we fix the raw conditions $c$ and the input sampling
law, without differentiating through rollout sampling.
Writing $J_m=\partial X_g^m/\partial\theta$ and treating $w_m$ as detached,
differentiation gives:
\begin{equation}
 g_{\mathrm{CM}}=\E\sum_{m\in\mathcal M}
 w_mJ_m^\top\widehat\Delta_m.
 \label{eq:udm-moment-gradient}
\end{equation}
Auxiliary and student updates alternate, as in DMD and
MMD~\cite{yin2024dmd,salimans2024mmd}.

\noindent \textbf{Connection to DMD.}
For video, $r_v=0$ gives
$Z_{s_v}^v=\alpha_{s_v}^vX_g^v+\sigma_{s_v}^v\xi^v$.
Assume $(\sigma_{s_m}^m)^2-r_m^2>0$ for every active modality
and exact conditional-moment estimates.
Independent video re-noising then gives:
\begin{equation}
 \begin{aligned}
 &\nabla_{z^v}\log P_\theta(z\mid s,c)
 -\nabla_{z^v}\log Q_s(z\mid c)\\
 &\qquad=\frac{\alpha_{s_v}^v}{(\sigma_{s_v}^v)^2}
   \bigl(M_v(z,s,c)-T^v(z,s,c)\bigr).
 \end{aligned}
 \label{eq:udm-score-decomposition}
\end{equation}
To connect this correction to DMD~\cite{yin2024dmd}, consider the
reverse KL between the generated and fixed reference noisy distributions.
With $s,c$ and the input sampling law held fixed, assume finite
reverse KL and sufficient regularity for pathwise differentiation.
Its gradient can be written as:
\begin{equation}
 \begin{aligned}
 &\nabla_\theta\mathrm{KL}\bigl(P_\theta(\cdot\mid s,c)\|Q_s(\cdot\mid c)\bigr)\\
 &\quad=\E\!\left[
 (\partial_\theta Z_s)^\top
 \left.
 \bigl(\nabla_z\log P_\theta(z\mid s,c)
 -\nabla_z\log Q_s(z\mid c)\bigr)
 \right|_{z=Z_s}
 \right].
 \end{aligned}
 \label{eq:udm-kl-score-gradient}
\end{equation}
Let $g_v^{\mathrm{KL}}$ denote the video-state contribution
to the KL gradient in \eqref{eq:udm-kl-score-gradient}.
Then
\begin{equation}
 \begin{aligned}
 g_v^{\mathrm{KL}}
 &=\E\!\left[
 (\partial_\theta Z_{s_v}^v)^\top
 \left.
 \bigl(\nabla_{z^v}\log P_\theta(z\mid s,c)
 -\nabla_{z^v}\log Q_s(z\mid c)\bigr)
 \right|_{z=Z_s}
 \right]\\
 &=\E\!\left[
 \frac{(\alpha_{s_v}^v)^2}{(\sigma_{s_v}^v)^2}
 J_v^\top\bigl(M_v(Z_s,s,c)-T^v(Z_s,s,c)\bigr)
 \right].
 \end{aligned}
 \label{eq:udm-dmd-gradient}
\end{equation}
The second equality follows from
\eqref{eq:udm-score-decomposition} and
$\partial_\theta Z_{s_v}^v=\alpha_{s_v}^vJ_v$.
With $w_v=(\alpha_{s_v}^v)^2/(\sigma_{s_v}^v)^2$, the video term in
\eqref{eq:udm-moment-gradient} equals $g_v^{\mathrm{KL}}$,
recovering the corresponding ideal DMD gradient contribution.
In practice, detached normalization weights yield a reweighted
DMD-style surrogate update.
The full hybrid update, which uses a different audio construction,
is not generally the gradient of this joint KL.

\noindent \textbf{Connection to MMD.}
For audio, \eqref{eq:udm-markov-posterior} uses the posterior
construction of MMD~\cite{salimans2024mmd}.
The audio term in \eqref{eq:udm-moment-gradient} follows its
detached clean-space conditional-moment update form.

\section{Performance at 360p}
\label{app:performance-360p}

\subsection{Generation Quality}
\label{app:quality-360p}
Consistent with the 540p results, Plan2Stream delivers strong
visual and audio quality at 360p across tasks
(Tables~\ref{tab:av-quality-360p}--\ref{tab:video-quality-360p}).
Long streams retain high subject and background consistency,
while image-conditioned generation preserves reference-image content.
\begin{table}[H]
    \centering
    \caption{\textbf{Plan2Stream generation quality at 360p.} We use the same 100 HDTF samples, task inputs, output durations, and metrics as the Plan2Stream rows in Table~\ref{tab:audio-conditioned-video-quality}. Outputs are $640\times352$ for T2AV/TA2V and $480\times480$ for IT2AV/ITA2V, preserving the input-image aspect ratio.}
    \label{tab:av-quality-360p}
    \footnotesize
    \setlength{\tabcolsep}{3pt}
    \renewcommand{\arraystretch}{1.12}
    \begin{tabularx}{\linewidth}{@{}l>{\raggedright\arraybackslash}Xccccccccc@{}}
        \toprule
        \multirow{2}{*}{\textbf{Task}} & \multirow{2}{*}{\textbf{Inputs}}
        & \multicolumn{4}{c}{\textbf{AV-Quality}}
        & \multicolumn{2}{c}{\textbf{AV Consistency}}
        & \makecell{\textbf{Identity}\\\textbf{Preservation}}
        & \multicolumn{2}{c}{\textbf{AV-Synchrony}} \\
        \cmidrule(lr){3-6}\cmidrule(lr){7-8}\cmidrule(lr){9-9}\cmidrule(l){10-11}
        & & FVD$\downarrow$ & FAD$\downarrow$ & IQA$\uparrow$ & ASE$\uparrow$ & CLIP$\uparrow$ & CLAP$\uparrow$ & CSIM$\uparrow$ & Sync-C$\uparrow$ & Sync-D$\downarrow$ \\
        \midrule
        T2AV & T & 374.11 & 11.67 & 4.92 & 3.34 & 0.28 & 0.36 & \textemdash & 5.45 & 6.45 \\
        \midrule
        IT2AV & T+I & 124.16 & 5.43 & 4.14 & 2.68 & 0.29 & 0.38 & 0.85 & 6.79 & 5.37 \\
        \midrule
        TA2V & T+A & 390.44 & \textemdash & 4.92 & 3.37 & 0.30 & \textemdash & \textemdash & 9.21 & 8.70 \\
        \midrule
        ITA2V & T+I+A & 119.68 & \textemdash & 4.23 & 2.68 & 0.29 & \textemdash & 0.86 & 8.77 & 7.15 \\
        \bottomrule
    \end{tabularx}
\end{table}

\begin{table}[H]
    \centering
    \caption{\textbf{Plan2Stream audio--video generation at 360p and 60 seconds.} We evaluate the same 100 custom prompt sources and task input modalities as the \textit{Our prompts} block in Table~\ref{tab:long-av-60}, using the same metrics.}
    \label{tab:long-av-60-360p}
    \footnotesize
    \setlength{\tabcolsep}{3pt}
    \renewcommand{\arraystretch}{1.12}
    \begin{tabularx}{\linewidth}{@{}ll*{10}{>{\centering\arraybackslash}X}@{}}
        \toprule
        \multirow{2}{*}{\textbf{Task}}
        & \multirow{2}{*}{\textbf{Inputs}}
        & \multicolumn{2}{c}{\textbf{Quality}}
        & \multicolumn{2}{c}{\textbf{AV Alignment}}
        & \multicolumn{2}{c}{\textbf{Instruction}}
        & \multicolumn{2}{c}{\textbf{Consistency}}
        & \multicolumn{2}{c}{\textbf{Quality Drift}} \\
        \cmidrule(lr){3-4}\cmidrule(lr){5-6}\cmidrule(lr){7-8}\cmidrule(lr){9-10}\cmidrule(l){11-12}
        & & VQ$\uparrow$ & AQ$\uparrow$
        & \makecell{AV\\Align$\uparrow$} & \makecell{AV\\Sync$\downarrow$}
        & VIF$\uparrow$ & AIF$\uparrow$
        & SC$\uparrow$ & BC$\uparrow$
        & VQ-D$\downarrow$ & AQ-D$\downarrow$ \\
        \midrule
        T2AV & T & 4.39 & 3.59 & 0.336 & 0.023 & \textemdash & \textemdash & 0.987 & 0.973 & 0.61 & 0.61 \\  
        IT2AV & T+I & 4.09 & 3.50 & 0.340 & 0.026 & \textemdash & \textemdash & 0.984 & 0.968 & 0.66 & 0.54 \\  
        TA2V & T+A & 4.29 & \textemdash & 0.379 & 0.033 & \textemdash & \textemdash & 0.987 & 0.972 & 0.62 & \textemdash \\  
        ITA2V & T+I+A & 4.26 & \textemdash & 0.372 & 0.035 & \textemdash & \textemdash & 0.984 & 0.969 & 0.70 & \textemdash \\  
        TA2AV & T+A & 4.27 & 4.28 & 0.378 & 0.025 & \textemdash & \textemdash & 0.983 & 0.969 & 0.71 & 0.56 \\  
        ITA2AV & T+I+A & 4.18 & 4.40 & 0.368 & 0.020 & \textemdash & \textemdash & 0.981 & 0.965 & 0.67 & 0.50 \\  
        \bottomrule
    \end{tabularx}
    \par
\end{table}

\begin{table}[H]
    \centering
    \caption{\textbf{Plan2Stream video generation at 360p and 60 seconds.} T2V and IT2V use the same VBench prompts and VBench-I2V inputs as Table~\ref{tab:video-quality}, with the same metrics and evaluation protocol.}
    \label{tab:video-quality-360p}
    \footnotesize
    \setlength{\tabcolsep}{4pt}
    \renewcommand{\arraystretch}{1.12}
    \begin{tabularx}{\linewidth}{@{}l*{7}{>{\centering\arraybackslash}X}@{}}
        \toprule
        \textbf{Task} & \makecell{Quality\\Score$\uparrow$} & \makecell{Semantic\\Score$\uparrow$} & \makecell{Total\\Score$\uparrow$} & SC$\uparrow$ & BC$\uparrow$ & MS$\uparrow$ & DD$\uparrow$ \\
        \midrule
        T2V & 83.73 & 75.34 & 82.05 & 97.24 & 97.76 & 98.62 & 70.64 \\
        \midrule
        \textbf{Task} & \makecell{Quality\\Score$\uparrow$} & \makecell{I2V\\Subject$\uparrow$} & \makecell{I2V\\Background$\uparrow$} & SC$\uparrow$ & BC$\uparrow$ & MS$\uparrow$ & DD$\uparrow$ \\
        \midrule
        IT2V & 82.95 & 97.23 & 98.24 & 98.00 & 97.31 & 98.85 & 84.61 \\
        \bottomrule
    \end{tabularx}
    \par
\end{table}

\subsection{Streaming Performance}
\label{app:runtime-performance}
On four GPUs, Plan2Stream achieves 57.80 FPS with a 2.03 second
first output latency at 360p, compared with 24.12 FPS and
2.65 seconds at 540p (Table~\ref{tab:runtime-performance}),
providing higher throughput and lower startup latency.

\begin{table}[H]
    \centering
    \begin{minipage}{0.49\linewidth}
\centering
\caption{\textbf{End-to-end streaming performance.} Throughput and first-output latency are measured end to end.}
\label{tab:runtime-performance}
\fontsize{8}{9.5}\selectfont
\setlength{\tabcolsep}{2pt}
\renewcommand{\arraystretch}{1.1}
\begin{tabular*}{\linewidth}{@{\extracolsep{\fill}}lccc@{}}
    \toprule
    \textbf{Resolution} & \textbf{GPUs} & \makecell{\textbf{E2E}\\\textbf{FPS}$\uparrow$} & \makecell{\textbf{First Output}\\(s)$\downarrow$} \\
    \midrule
    \multirow{2}{*}{$640\times352$} & 2 & 32.49 & 3.05 \\
    & 4 & 57.80 & 2.03 \\
    \midrule
    \multirow{2}{*}{$960\times544$} & 2 & 11.96 & 4.17 \\
    & 4 & 24.12 & 2.65 \\
    \bottomrule
\end{tabular*}

    \end{minipage}
\end{table}

\section{Training Details}
\label{app:training-details}

Table~\ref{tab:training-settings} lists the optimization settings
for causal adaptation, hybrid initialization with ground-truth
histories, short on-policy refinement, and long rollout training.
All phases use AdamW.
The backbone, four-step distilled samplers, and chunk durations
follow Section~\ref{sec:experimental-setup}.

\noindent \textbf{Streaming and rollout settings.}
Each stage retains one sink chunk and three recent chunks.
The rolling plan window spans $T_{\mathrm{win}}=28/3\,\mathrm{s}$.
Planning RoPE coordinates are bounded above by $T_p=40/3\,\mathrm{s}$.
Long audio--video training uses 32-second rollouts with
segmented prompts constructed as described in
Section~\ref{sec:long-form-data}.
\begin{table}[!ht]
    \centering
    \caption{\textbf{Training hyperparameters.} Paired entries report the backbone or student ($G$) and auxiliary model ($A$), in that order. LR denotes learning rate, batch sizes are effective global batches. The update ratio $A:G$ specifies the auxiliary-to-student update schedule. Dashes indicate inapplicable settings.}
    \label{tab:training-settings}
    \small
    \setlength{\tabcolsep}{4pt}
    \renewcommand{\arraystretch}{1.3}
    \begin{tabularx}{\linewidth}{@{}p{0.26\linewidth}*{4}{>{\centering\arraybackslash}X}@{}}
        \toprule
        \textbf{Training phase}
        & \makecell{\textbf{Optimizer}\\($G/A$)}
        & \makecell{\textbf{LR}\\($G/A$)}
        & \makecell{\textbf{Global batch}\\($G/A$)}
        & \makecell{\textbf{Update ratio}\\$A:G$} \\
        \midrule
        Causal adaptation
        & AdamW / ---
        & $10^{-5}$ / ---
        & 120 / ---
        & --- \\
        Few-step initialization
        & AdamW / AdamW
        & \makecell{$4\times10^{-6}$ /\\$2\times10^{-5}$}
        & \makecell{48 / 48 (plan)\\32 / 32 (synth.)}
        & $1:1$ \\
        Short on-policy refinement
        & AdamW / AdamW
        & \makecell{$2\times10^{-6}$ /\\$4\times10^{-7}$}
        & 32 / 64
        & $5:1$ \\
        Long rollout training
        & AdamW / AdamW
        & \makecell{$2\times10^{-6}$ /\\$4\times10^{-7}$}
        & 32 / 32
        & $5:1$ \\
        \bottomrule
    \end{tabularx}
\end{table}

\end{document}